\documentclass[10pt,twocolumn,letterpaper]{article}
\usepackage[pagenumbers]{cvpr}
\providecommand{\nolinenumbers}{}
\usepackage[T1]{fontenc} %

\usepackage{cuted} %

\usepackage{currfile} %

\usepackage{caption} %

\usepackage{booktabs}
\usepackage{placeins}
\usepackage{multirow}
\usepackage{array}
\usepackage{tabularx}
\newcolumntype{L}{>{\raggedright\arraybackslash}X}
\newcolumntype{P}[1]{>{\raggedright\arraybackslash}p{#1}}
\usepackage{xspace}
\usepackage{amsmath,amssymb}
\newcommand{\bench}{\textsc{PokéLogic}\xspace}
\newcommand{\ours}{\textsc{PokéWorld}\xspace}
\newcommand{\game}{Pokémon Emerald\xspace}
\DeclareCaptionType[fileext=loa]{algofloat}[Algorithm]
\definecolor{cvprblue}{rgb}{0.21,0.49,0.74}
\usepackage[breaklinks,colorlinks,allcolors=cvprblue]{hyperref}
\providecommand{\backrefsetup}[1]{}
\hypersetup{
  pdftitle={PokéWorld: Training Video World Models for an Hours-Long Role-Playing Game},
  pdfauthor={Minhyuk Hwang, Joonghyuk Shin, Jaesik Park},
}
\usepackage[capitalize]{cleveref}
\crefname{algofloat}{Alg.}{Algs.}
\Crefname{algofloat}{Algorithm}{Algorithms}

\definecolor{jscolor}{HTML}{00A651}
\definecolor{mhcolor}{HTML}{6A3DFF}
\definecolor{jhcolor}{HTML}{FF6A00}

\title{\ours: Training Video World Models\\for an Hours-Long Role-Playing Game}

\author{%
Minhyuk Hwang\qquad
Joonghyuk Shin\qquad
Jaesik Park\\[4pt]
Seoul National University\\[8pt]
{\normalsize\url{https://sisyphm.com/pokeworld-page/}}%
}

\begin{document}
\maketitle
\begin{strip}
\centering
\includegraphics[width=\linewidth]{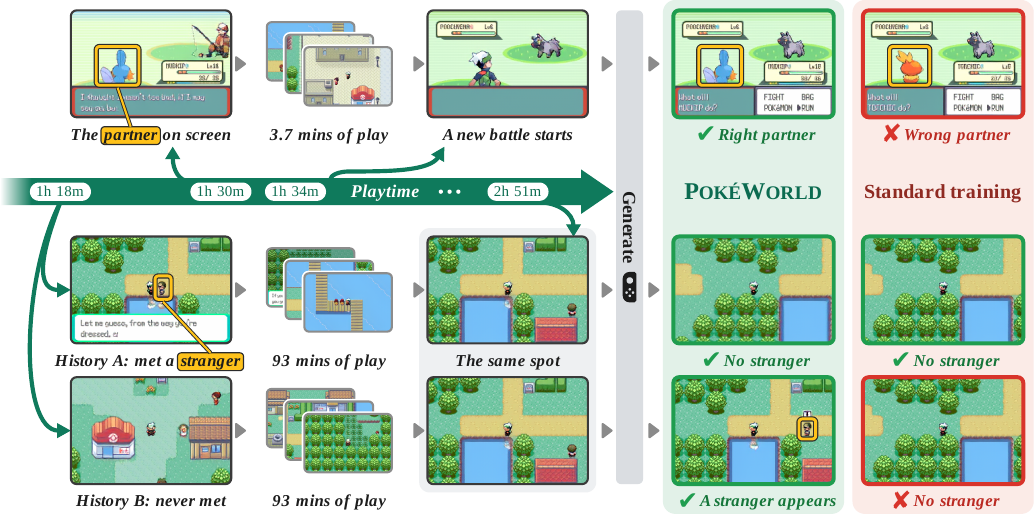}
\captionof{figure}{\textbf{History-dependent cases in \game.}
The model first processes the preceding history, then generates the continuation in closed loop.
\emph{Above the time axis:} the partner (boxed) was last seen 3.7\,min earlier and should reappear with the same identity when a new battle starts.
\emph{Below:} two histories reach the same spot with the same inputs, but only in history A has the player already met the stranger (93\,min earlier).
The stranger should approach only in history B.
\ours generates the correct outcome in both cases, whereas the same backbone trained in the standard way on the same data shows a different partner and does not start the event.}
\label{fig:teaser}
\end{strip}

\begin{abstract}
Video world models show plausible generation following interactive inputs, yet their outcomes can disagree with distant history.
To our knowledge, we are the first to study this gap over hours of play: in \game, choices made minutes to hours earlier determine what appears on screen or whether a story event should occur.
Lacking such a benchmark, we construct {\upshape\bench} from gameplay annotated with program state, testing input effects, persistence and history-dependent events, including whether the model recalls the Pokémon chosen at the start (the partner) and starts story events consistent with past gameplay.
Using this benchmark, we find that standard training fails on long-context game logic and propose {\upshape\ours}, a three-stage training recipe: (1) pretraining on short clips, (2) stateful training and (3) paired rollout training.
Stateful training carries the model's state through whole playthroughs to train recall of past facts, and paired rollout training teaches their use in story events by letting it continue from its own frames after two histories that require different outcomes.
In closed-loop tests initialized from recorded history, our recipe improves partner recall from 31\% to 91\% and the history score from 1\% to 86\%, compared with standard training of the same backbone on the same data and training ticks.
We also provide extensive analyses, probing how game logic evolves inside the model.%
\end{abstract}
\section{Introduction}
\label{sec:intro}

Video world models trained on games such as DOOM, Counter-Strike and Minecraft now simulate gameplay at interactive rates with high visual quality~\cite{valevski2025gamengen,alonso2024diamond,decart2024oasis,bruce2024genie,parkerholder2025genie3}, but their reported memory ranges from seconds to a minute~\cite{valevski2025gamengen,alonso2024diamond,parkerholder2025genie3}.
Role-playing games (RPGs) pose a longer-term challenge: events from far earlier in play determine later outcomes, and visual fidelity or controllability alone does not guarantee consistency with earlier choices~\cite{motamed2025do,vafa2024worldmodel}.

To study history-dependent game logic, we choose \game, from a new game to the first gym badge.
For instance, the Pokémon chosen at the start, which we call the \emph{partner}, must reappear with the same identity in later battles after being hidden for minutes, and a stranger should approach only if the player has not met him yet (\cref{fig:teaser}).
From complete playthroughs recorded with frames, button inputs and program state, we construct a benchmark, \bench, which tests responses to button inputs, persistence of past facts and occurrence of story events.
Each test builds memory with the preceding recording and grades the continuation generated in closed loop.

With \bench, we find that standard training on short clips, used for most video world models, learns control but fails to keep and use the memory for long-context game logic.
It often generates the wrong place after the overworld (the top-down view where the player walks around) is hidden by a battle or menu UI, and fails to recall the correct partner (\cref{sec:standard}).
We identify three limitations of current training.
First, each training clip starts with an empty state.
If the partner was last seen before the clip starts, nothing inside the clip tells which Pokémon was chosen.
Second, predictions that require this kind of recall are rare, only about 0.2\% of frames.
Finally, the model is always trained with all the recorded frames as its context.
When an event has already started in them, the model only has to continue it, so it never learns to decide whether the event should start.

Building upon these findings, we present \ours, a three-stage training recipe: (1) pretraining on short recorded clips, followed by (2) stateful training and (3) paired rollout training (\cref{sec:recipe}).
Rather than designing an external memory for the game, we adopt the architecture of existing recurrent video world models and focus on training.
\emph{Stateful training} carries recurrent state through whole playthroughs across segments, and concentrates training on moments that require past facts.
An auxiliary readout loss supervises register tokens that the generator reads and writes.
It uses program-state annotations only during training.
At test time, the model reads only frames and inputs.
\emph{Paired rollout training} adds practice of story events on self-rollouts, where the model continues from its own generated frames.
Practice uses history pairs where the same screen and inputs must lead to two different outcomes, so that the model decides them from memory.
All three stages use a recurrent backbone where each channel of the state has its own retention rate, allowing past facts to persist in some channels while other channels process the current screen.

From the same pretrained model, the recipe raises partner recall from 31\% to 91\% and the history score from 1\% to 86\%, relative to standard training on the same data and training ticks.
Replacing or erasing parts of the recurrent state shows that place, partner and story states each localize to a single head, where one channel keeps its fact for minutes while most other channels forget it within a second (\cref{sec:analysis}).
The ablations separate learning into two aspects that are not equivalent: storing those facts, and using them.
Together, the recipe, benchmark and state analysis identify training choices that make video world models learn long-context game logic.
\begin{figure*}[t]
\centering
\includegraphics[width=\linewidth]{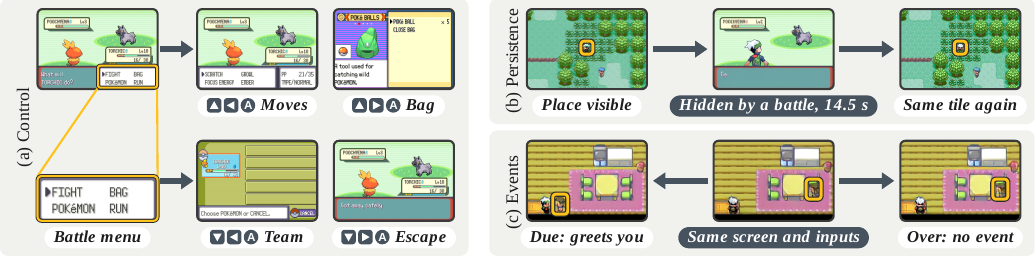}
\caption{\textbf{Examples of control, persistence and event logic in \bench.}
One example from each of the three categories.
\emph{(a)} Four button sequences in the battle menu lead to four different outcomes, and generated frames must follow the supplied inputs.
\emph{(b)} The player must return to the same tile after a battle.
\emph{(c)} Two distinct histories reach the same place.
The rival's mother must greet the player within 1\,s of the recorded start if the scene is due, and remain inactive if it already happened.}
\label{fig:benchmark}
\end{figure*}

\section{Related work}
\label{sec:related}

\paragraph{Long context in game world models.}
Video world models follow player inputs to simulate games at interactive rates~\cite{valevski2025gamengen,alonso2024diamond,decart2024oasis,bruce2024genie,parkerholder2024genie2,parkerholder2025genie3,hadsell2026genie4,kanervisto2025wham,he2025matrixgame,wang2026matrixgame, shin2026motionstream, li2025hunyuangamecraft,hafner2025dreamer4}.
To use longer histories, methods retrieve past frames~\cite{xiao2025worldmem,yu2025context,li2025vmem,chen2025vrag}, build spatial memories~\cite{wu2025video,wang2026latentspatial}, guide generation with past observations~\cite{song2025historyguidance}, or use recurrent and state-space backbones~\cite{chen2025rad,po2025longcontext,savov2025statespacediffuser,king2026echomemory}.
These studies mainly consider open worlds, where memory is often tested by similarity when returning to a previously visited place.
Recurrent models differ in \emph{retention}, the gate that scales the previous state at every step: Mamba-2 and the gated delta rule share one factor across a head~\cite{dao2024mamba2,yang2025gdn}, while gated linear attention and GDN-2 give each key channel its own~\cite{yang2024gla,hatamizadeh2026gated}.
Other work keeps game state outside the model~\cite{chen2025model} or predicts it on screen~\cite{lin2026stateplay}, and studies hidden-state tracking in synthetic settings such as a shell game~\cite{shin2026can}.
In contrast, we use game state only to supervise training.
At test time, the model receives only frames and player inputs.

\paragraph{Evaluating world models.}
Video benchmarks evaluate generation quality and how well outputs follow the given conditions~\cite{unterthiner2018fvd,huang2024vbench,zheng2025vbench20,duan2025worldscore,li2025worldmodelbench}.
Recent benchmarks also test memory and consistency~\cite{lian2025loopnav,ye2026mind,zhang2026mbench,lu2026current,ma2026out,ying2026wbench}, including objects that change out of view~\cite{chen2026memobench} and events executed by a program~\cite{huang2026prowbench}.
They judge outcomes through pixel comparisons, revisits or vision-language models.
True state is also used to evaluate sequence models~\cite{li2023othello,vafa2024worldmodel} and annotated action-game video~\cite{li2026wildworld}.
In contrast, \bench tests memory for correctness rather than plausibility.
Each test has one right outcome, given by the game's program state, that depends on play from minutes to hours earlier.

\paragraph{Training autoregressive models.}
Scheduled sampling and DAgger use a model's own predictions during training to reduce the mismatch with rollout~\cite{bengio2015scheduled,ross2010a}.
Diffusion forcing~\cite{chen2024diffusionforcing} and self-forcing and related methods~\cite{huang2025selfforcing,yin2024from,po2025bagger,guo2025endtoend,huang2026live,xue2026ringforcing} address related problems in video generation, mainly to reduce drift.
We use self-rollouts for a different purpose, to practice when a story event should start (\cref{sec:practice}).
Self-forcing also feeds generated frames back but detaches the key-value cache of previous frames~\cite{huang2025selfforcing}.
We detach only the generated frames, so gradients still reach earlier ticks through the recurrent state.
For reading memory, we add register tokens~\cite{darcet2024registers}, supervised with program state during training~\cite{mo2026worldweaver}.

\paragraph{Probing and causal interventions.}
Probes test whether facts can be decoded from a model's representations~\cite{li2023othello,nanda2023emergent}, but a fact may be decoded even when the model fails to use it in generation~\cite{ravichander2020probing,hewitt2019control}.
Causal interventions address this by changing part of a model's internal state and checking whether its output changes~\cite{vig2020causal,geiger2023das}, and have located where facts are stored~\cite{meng2022rome,sensharma2024mamba}.
We apply such interventions to the recurrent state (\cref{sec:analysis}).
\begin{table*}[t]
\centering
\caption{\textbf{Game logic of video world models} (\% passed; nine held-out playthroughs, three seeds).
The last three models are trained further from the pretrained ones on the 73 training playthroughs, with matched training ticks.
\emph{Effective/Ignored}: presses with an effect / ignored presses;
\emph{Branch}: counterfactual inputs;
\emph{Place}: location after an occlusion;
\emph{No replay}: finished events stay finished; \emph{On time / False}: events start on time when due / where forbidden ($^\dagger$never starting scores 100 on No replay and 0 on False);
\emph{History}: correct history-pair decisions (133 pairs, with eligible scenes weighted equally).
Intervals and all columns: \cref{app:results}.}
\label{tab:main}
\footnotesize
\setlength{\tabcolsep}{3pt}
\begin{tabular}{@{}lrrrrrrrrrr@{}}
\toprule
 & \multicolumn{3}{c}{Control} & \multicolumn{3}{c}{Persistence} & \multicolumn{3}{c}{Events} & \\
\cmidrule(lr){2-4} \cmidrule(lr){5-7} \cmidrule(lr){8-10}
Model & Effective & Ignored & Branch & Place & Partner & No replay$^\dagger$ & On time & False$^\dagger\!\downarrow$ & History & FVD$\downarrow$ \\
\midrule
Attention, pretrained & 29.4 & 96.9 & 76.9 & 4.5 & 29.0 & 99.9 & 4.8 & 0.0 & 0.1 & 192.6 \\
Mamba-2, pretrained & 38.0 & 92.1 & 66.3 & 5.6 & 32.4 & 98.5 & 9.1 & 0.0 & 0.0 & 133.5 \\
GDN-2, pretrained & 37.2 & 92.3 & 79.2 & 18.4 & 30.9 & 99.1 & 10.9 & 0.3 & 0.0 & 123.2 \\
\midrule
Standard training (GDN-2) & 96.7 & 100.0 & 91.2 & 50.8 & 30.8 & 99.3 & 71.2 & 0.3 & 0.9 & 106.1 \\
\ours (Mamba-2) & 95.7 & 97.6 & 81.4 & 55.0 & 54.9 & 97.5 & 91.9 & 2.9 & 37.8 & 107.2 \\
\ours (GDN-2) & 95.2 & 100.0 & 93.0 & 92.1 & 91.3 & 97.4 & 96.0 & 0.7 & 85.9 & 100.8 \\
\bottomrule
\end{tabular}
\end{table*}

\section{Setting}
\label{sec:setting}

\subsection{The game and the data}
\label{sec:data}

We study \game from the beginning of the game to the first gym badge, as in the speedrunning track of the PokéAgent Challenge~\cite{karten2026the}, averaging 2.25 hours of play with sixteen \emph{story scenes}, scripted events triggered by story progress (\cref{app:game}).
Each recorded playthrough consists of frames, button inputs and the program state.
Models operate in the Wan~2.2 VAE latent space~\cite{wan2025}.
Each latent frame, a \emph{tick}, encodes four real frames (1/15\,s).

Pretraining uses a corpus of 7.6M ticks consisting of short clips of menu interactions, battles, tours of every map, and several playthroughs (\cref{app:data}).
A second specialized dataset contains complete playthroughs annotated with program state: 61 scripted and 12 human playthroughs for training (8.85M ticks), plus nine playthroughs held out for evaluation, three per partner.
Each playthrough runs from a new game to the first gym badge.
The scripted player varies routes, battles, shopping and menu use across plays.

\subsection{Evaluation}
\label{sec:eval}
\label{sec:protocol}
\label{sec:validity}

\bench generates tests by a fixed rule from held-out playthroughs and evaluates three aspects of game logic (\cref{fig:benchmark}).
Each test specifies a start tick $t_0$, an end tick $t_1$, button inputs $a$ and an expected outcome from program state, which the model never receives.
The model builds memory from all recorded frames $x$ and inputs before $t_0$, potentially hours of play, then generates a closed-loop rollout:
\begin{equation}
\hat x_{t_0:t_1} \sim p_\theta\big(\cdot \mid x_{<t_0},\, a_{\le t_1}\big).
\label{eq:test}
\end{equation}
Graders score the generated frames as follows.

\paragraph{Control: responding to inputs.}
These tests check whether each button input changes the screen as it does in the game, and only when it should.
\emph{Effective} requires a text box to open within $\pm8$ ticks of its recorded onset, after a press of the A button that opens one in the recording.
\emph{Ignored} requires no new text box after an A press that has no effect.
\emph{Branch} requires the rollout to match the given input's outcome more closely than those of alternative inputs recorded from the same game state, by a fixed margin.
Branch averages overworld, battle and dialogue contexts equally.

\paragraph{Persistence: recalling past facts.}
These tests check facts that were shown earlier but are hidden when the test begins, so the model can recover them only from memory.
\emph{Place} requires generating the player on the exact map and tile after a battle, menu UI or screen fade, where the location is hidden for a certain period.
\emph{Partner} requires generating the correct identity of the partner Pokémon, chosen at an early stage, when it reappears.
\emph{No replay} requires remembering that a certain event is completed, so that it remains inactive when its location is revisited.

\paragraph{Events: following story progress.}
These tests begin before a story event's trigger and check whether it starts only when the story calls for it.
\emph{On time} requires the event to start within 16 ticks (about 1\,s) of its recorded onset, when conditions are met to trigger the event.
\emph{False} is the rate of starts where the event must not start (the conditions are not met yet).
\emph{History} requires distinguishing the two histories of each history pair.
Each history pair consists of two independent sequences with different pasts, but the same screen just before the trigger and identical subsequent inputs, leading to different outcomes.
A pair passes only when each generated continuation is closer to the recorded outcome of its own history than to that of the other history.
We keep only the pairs that are not distinguishable from screens alone, testing whether the model actually recalls the fact.
History weights each scene equally (\cref{app:scoring}).

Each test uses three noise seeds shared across models.
We also report FVD for visual fidelity~\cite{unterthiner2018fvd}.
All graders pass every test on the real recording and agree with blind human labels in 98\% of judged cases.
\Cref{app:benchmark} specifies every table column, grader and aggregation rule.

\subsection{Model and standard training}
\label{sec:model}
\label{sec:pretrain}

At each tick $t$, the model generates one latent frame conditioned on the player's input $a_t$ and recurrent state $h_t$:
\begin{equation}
\hat x_t = G_\theta(\epsilon_t;\, h_t, a_t), \qquad h_{t+1} = U_\theta(h_t, x_t, a_t),
\label{eq:model}
\end{equation}
where $\epsilon_t \sim \mathcal{N}(0, I)$ and $h_t$ summarizes the preceding history.
The update uses the recorded frame $x_t$ while processing a given history and the generated frame $\hat x_t$ during closed-loop rollout.
$G_\theta$ and $U_\theta$ share one network (generation and update details in \cref{app:training}).
We mainly use GDN-2~\cite{hatamizadeh2026gated} as the backbone and compare it with Mamba-2~\cite{dao2024mamba2} and a Transformer~\cite{vaswani2017attention} with attention over the last 48 ticks.
Unlike hybrid video state-space models~\cite{po2025longcontext}, neither recurrent backbone contains attention layers.
The recurrent backbones' retention mechanisms are described in \cref{sec:backbone}.

Standard training learns from recorded clips, as in prior game world models~\cite{valevski2025gamengen,alonso2024diamond}.
We use diffusion forcing~\cite{chen2024diffusionforcing} with a randomly chosen clean prefix~\cite{po2025longcontext}: the frames after the prefix receive independent noise levels, and the model minimizes the per-tick rectified-flow loss $\ell_\theta(x_t \mid h_t, a_t)$ (\cref{eq:loss}).
Each clip starts from an empty state.
All three backbones receive 120k pretraining updates on the pretraining corpus (clip lengths in \cref{app:training}).
We also continue standard training of GDN-2 on the recipe's specialized corpus consisting of 73 playthroughs for 153.6M training ticks, approximately matching the recipe's last two stages combined (152M ticks).
This \emph{standard-training} model controls for the added data and training ticks.

\begin{figure*}[t]
\centering
\includegraphics[scale=0.93]{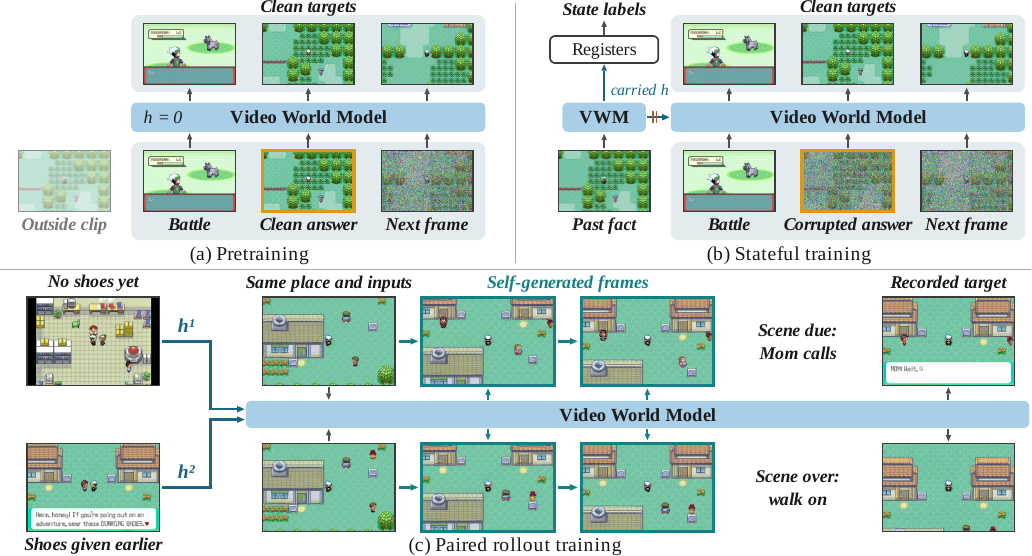}
\caption{\textbf{Training on past facts and their consequences.}
\emph{(a)} Pretraining clips start with an empty state.
Once a fact appears, later predictions can copy it from the nearby past.
\emph{(b)} Stateful training carries state across windows and corrupts revealing input frames while retaining their clean versions as targets.
\emph{(c)} Paired rollout training rolls out generated frames from the same place and inputs after two different histories, each with its own target outcome.}
\label{fig:method}
\end{figure*}

\section{Standard training and its limitations}
\label{sec:standard}

\subsection{What standard training learns}
\label{sec:exp:main}

We first evaluate the three pretrained backbones on \bench (\cref{tab:main}).
All three follow most inputs and ignore ineffective presses, but rarely respond to effective presses on time and fail almost every test that needs memory.

Continuing standard training on the playthroughs improves control and timing, indicating that more data and training suffice for simple game logic.
For GDN-2, effective presses on time rise from 37\% to 97\% and events on time from 11\% to 71\%.
Memory does not improve in the same way: Place rises only from 18\% to 51\%, Partner stays at chance (31\% against 33\%), and History stays below 1\% (results by gap length in \cref{tab:span}).

\subsection{Why standard training fails to use history}
\label{sec:why}
\label{sec:shortcut}

Although the full history is given at test time, training provides insufficient supervision for using it (\cref{app:diagnosis}).

\paragraph{Clips start with zero context.}
Each clip spans at most 102\,s and starts with an empty state.
If the partner last appeared before the clip begins, the model must predict its reappearances without knowing which Pokémon was chosen.
The several-minute gaps in \cref{fig:teaser} exceed any clip.

\paragraph{Ticks that need memory are extremely sparse.}
Only 0.2\% of training ticks reveal content hidden for more than 0.5\,s, such as the partner entering battle or the overworld returning after a menu.
For our trained models, giving 26\,s of history instead of one second in this diagnosis reduces loss by about 30\% at these ticks, but only 5\% over evenly sampled ticks (\cref{tab:lossshare}).
The standard loss therefore gives little weight to the predictions that benefit most from memory.

\paragraph{Recorded frames reveal events once they start.}
Under diffusion forcing, the model predicts each frame from the preceding recorded frames.
Once a story scene starts in the recording, those frames already show it, such as a character walking toward the player, so the rest of the scene can be predicted by continuing what is on screen.
Only the first frame requires deciding from history whether the scene should start, so these onsets receive little training signal.
In one-step tests, the standard-training model continues 99.8\% of the changes already under way but starts only 73\% of those newly triggered by the story (\cref{app:diagnosis}).

\section{A recipe for long-context training}
\label{sec:recipe}
\label{sec:method}

We train \ours in three stages, all on the same GDN-2 backbone with independent channel retention (\cref{fig:method}).
We adopt the architecture of a recurrent video world model and add no game-specific memory mechanism.
\emph{Pretraining} is the standard training of \cref{sec:pretrain}.
\emph{Stateful training} then trains recovery of facts that have left the screen on the 73 playthroughs, combining carried state, hidden answers and supervised registers.
\emph{Paired rollout training} practices story events that depend on those facts, with paired histories and gradients through recurrent state.

\begin{table}[t]
\centering
\caption{\textbf{Ablations} (\% passed).
Each row changes one ingredient of its stage's full model.
95\% intervals are at most $\pm5$ for Place and Partner, and $\pm16$ for On time in (a) and $\pm11$ in (b).
All columns: \cref{tab:abl_all}.}
\label{tab:ablations}
\footnotesize
\setlength{\tabcolsep}{1.8pt}
\begin{tabular}{@{}lrrrrrr@{}}
\toprule
 & \multicolumn{1}{c}{Control} & \multicolumn{2}{c}{Persistence} & \multicolumn{3}{c}{Events} \\
\cmidrule(lr){2-2} \cmidrule(lr){3-4} \cmidrule(lr){5-7}
Variant & Effective & Place & Partner & On time & False$\downarrow$ & History \\
\midrule
\multicolumn{7}{@{}l}{\emph{(a) Stateful training (16k updates)}} \\[1pt]
\textbf{Stateful training} & 95.2 & 89.8 & 90.1 & 54.8 & 0.4 & 16.8 \\
no carried memory & 93.8 & 85.2 & 41.0 & 46.5 & 0.0 & 2.1 \\
readout on the state & 94.8 & 89.5 & 52.0 & 54.5 & 1.3 & 8.8 \\
no hidden answers & 94.2 & 60.3 & 35.6 & 66.4 & 1.9 & 3.4 \\
no registers, no readout & 93.8 & 84.0 & 41.4 & 45.7 & 0.0 & 1.1 \\
Mamba-2 backbone & 92.0 & 55.1 & 61.3 & 45.5 & 0.1 & 6.7 \\
\midrule
\multicolumn{7}{@{}l}{\emph{(b) Paired rollout training from (a) (2k updates)}} \\[1pt]
\textbf{Full recipe} & 95.2 & 92.1 & 91.3 & 96.0 & 0.7 & 85.9 \\
no history pairs & 93.1 & 90.4 & 91.6 & 97.7 & 0.7 & 0.2 \\
recorded context & 92.9 & 90.2 & 91.1 & 82.3 & 0.3 & 68.1 \\
with the frame gradient & 95.5 & 87.6 & 91.0 & 97.0 & 1.3 & 71.3 \\
Mamba-2 backbone & 95.7 & 55.0 & 54.9 & 91.9 & 2.9 & 37.8 \\
\bottomrule
\end{tabular}
\end{table}
The full recipe raises Place from the standard-training model's 51\% to 92\%, Partner from 31\% to 91\% and History from 1\% to 86\%, with similar Control scores, false starts below 1\% and the lowest FVD among the evaluated models (\cref{tab:main}).
\Cref{tab:ablations} ablates each ingredient within its stage.

Program-state annotations specify which moments need memory, how to pair histories and the targets for an auxiliary readout.
At test time, the model receives only frames and inputs.
Stateful training and paired rollout training run for 16k and 2k updates on four GPUs (152M training ticks; \cref{tab:hparams}).
Generation runs at 3.3$\times$ real time on one GPU.

\subsection{Stateful training}
\label{sec:stateful}

\paragraph{Carrying recurrent state across windows.}\label{sec:carry}
The recurrent state is compact: each GDN-2 head summarizes the entire history in a fixed-size $128\times128$ matrix (\cref{eq:gdn}), whereas attention would need a cache that grows with the history.
We process each playthrough in successive windows of 1{,}536 ticks and pass these matrices unchanged from one window to the next, stopping gradients at each boundary (truncated BPTT~\cite{williams1990efficient}).
A window can then train the model to use facts observed before its start (\cref{sec:why}).
To verify this, an ablation that resets the state between windows reduces Partner from 90\% to 41\% and History from 17\% to 2\% (\cref{tab:ablations}a).
Place changes little (90\% to 85\%), since most of its gaps fit within a single window.

\paragraph{Hidden answers.}\label{sec:exams}
When the partner appears in a recorded battle, its first visible frame reveals its identity.
Later predictions receive that frame as context and can copy the partner instead of recalling it from earlier history.
In diffusion forcing~\cite{chen2024diffusionforcing}, frames have independently sampled noise levels, so a single nearly clean revealing frame can provide this shortcut even when other frames are noisy.
We therefore corrupt the frames at revealing ticks $R$, where a fact hidden from view reappears on screen (\cref{sec:why}).
They enter memory only at noise levels $\sigma \ge \sigma_{\min}$, while their clean versions remain prediction targets.
Stateful training minimizes
\begin{equation}
\mathcal{L}_{\text{mem}} = \sum_t w_t\, \ell_\theta(x_t \mid h_t, a_t) + \gamma\, \mathcal{L}_{\text{read}},
\label{eq:mem}
\end{equation}
with $w_t = \lambda > 1$ for $t \in R$ and $1$ otherwise, upweighting recall targets.
To sample them more often, each update adds two windows per GPU around them, initialized by replaying the preceding 1{,}536 ticks ($\lambda = 4$, $\sigma_{\min} = 0.85$, $\gamma = 0.1$; \cref{alg:memory}).
As an ablation, removing hidden-answer training ($\lambda = 1$, no noise floor, no added windows) reduces Place from 90\% to 60\% and Partner from 90\% to 36\% (\cref{tab:ablations}a).

\begin{figure}[t]
\centering
\includegraphics[width=0.95\columnwidth]{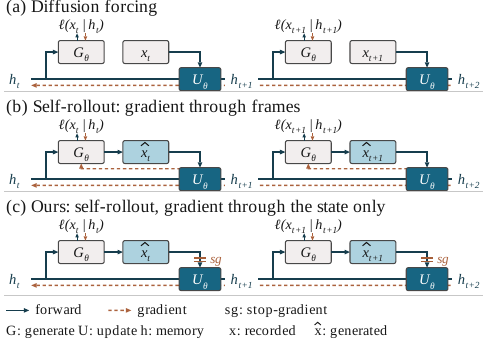}
\caption{\textbf{Gradient paths during training.}
$G_\theta$ generates a frame from $h_t$, and $U_\theta$ updates the state.
The flow loss always uses the recorded frame as its target.
\emph{(a)} Diffusion forcing~\cite{chen2024diffusionforcing} updates the state with recorded frames.
\emph{(b)} In a self-rollout, the generated frame adds a second gradient path between ticks, through $G_\theta$ (ablated in \cref{tab:ablations}b).
\emph{(c)} Ours detaches the generated frame (sg), so gradients reach earlier ticks only through the recurrent state. This raises held-out History from 71\% to 86\%.}
\label{fig:gradient}
\end{figure}
\paragraph{Supervised registers for reading memory.}\label{sec:registers}
To give the generator direct access to stored facts, we append sixteen register tokens~\cite{darcet2024registers} to each frame's 150 tokens.
They read and update recurrent state through the same scan as frame tokens.
At four depths, frame tokens attend to the previous tick's registers.
We supervise these registers with an auxiliary readout of 88 program-state fields, including location, story progress and the team ($\mathcal{L}_{\text{read}}$).
Replacing the registers with a readout directly on recurrent state gives 52\% on Partner, compared with 90\% when the readout supervises registers that the generator reads.
Without the registers and the readout, Partner falls to 41\% (\cref{tab:ablations}a).
Not only whether the stored state is supervised but also where the supervision is applied matters for how the state is used (\cref{tab:keepuse}).

\subsection{Paired rollout training}
\label{sec:paired}

\paragraph{Self-rollouts after history pairs.}\label{sec:practice}
After stateful training, events start on time in only 55\% of tests and History scores 17\%.
The state already contains story progress after stateful training (\cref{sec:use}), but training has provided insufficient practice using it to initiate a scene (\cref{sec:why}).
For each paired-rollout example, we first replay the recorded history until just before the scene's trigger.
The model then continues from its own generated frames (a self-rollout).
The recorded frames remain the training targets (window lengths and replay procedure in \cref{alg:decision}):
\begin{equation}
\begin{aligned}
\hat h_{t+1} &= U_\theta\big(\hat h_t,\ \mathrm{sg}(\hat x_t),\ a_t\big),\\
\mathcal{L}_{\text{dec}} &= \sum_t \ell_\theta(x_t \mid \hat h_t, a_t),
\end{aligned}
\label{eq:dec}
\end{equation}
where $\hat x_t$ is generated, $x_t$ is recorded, and $\mathrm{sg}$ stops the gradient through the generated frame (see below).
Practice windows include scene starts from the training playthroughs and their counterparts where the scene must remain inactive.
We also construct history pairs by using the emulator to repeat the approach to a trigger with the same position, inputs and random draws, once with the scene due and once with it already over.
Only the history distinguishes the required outcomes.
As with every rule of the game, the model learns these scenes from the training playthroughs.
History tests whether it applies them from memory in held-out playthroughs.
Each update retains the stateful-training objective on ordinary play to keep what it learned (\cref{alg:decision}).

Paired rollout training raises on-time event generation from 55\% to 96\% and History from 17\% to 86\% (\cref{tab:ablations}b).
Without history pairs, self-rollout training starts events on time just as often (98\%) but responds identically to the two pasts, and History falls to 0.2\%.
Keeping the pairs but using recorded frames as context on the same windows reaches 82\% on time and 68\% on History.

\paragraph{Gradients through the recurrent state.}\label{sec:stopgrad}
During self-rollouts, $h_t$ affects $h_{t+1}$ both directly through the recurrent update and through the generated frame $\hat x_t$ (\cref{fig:gradient}).
Gradients from later decisions reach earlier ticks only through the recurrent state, which trains the state to carry information to the trigger.
The generated frame is detached before the update (\cref{eq:dec}).
The per-tick flow loss still trains the generator.
Allowing gradients through generated frames gives similar accuracy on practiced training pairs (95\% vs.\ 94\%) but lower held-out History (71\% vs.\ 86\%; \cref{fig:an_stopgrad}).

\subsection{Independent retention across channels}
\label{sec:backbone}

The recipe needs a state that can incorporate new frames while preserving earlier facts.
Each GDN-2 head maintains a matrix state $S \in \mathbb{R}^{128\times128}$ and processes frame tokens with a gated delta rule~\cite{yang2025gdn}.
At token $i$,
\begin{equation}
S_i = \big(I - k_i (\beta_i \odot k_i)^\top\big)\,\mathrm{Diag}(\alpha_i)\,S_{i-1} + k_i\, (\omega_i \odot v_i)^\top,
\label{eq:gdn}
\end{equation}
where the token determines a key $k_i$, a value $v_i$ and three gates: retention $\alpha_i \in (0,1]^{128}$ and erasure $\beta_i$ for each key channel, and writing $\omega_i$ for each value channel.
These gates let one channel preserve a fact while others track the screen.

Applying the recipe to Mamba-2 raises on-time events from 45\% after stateful training to 92\% after paired rollout training, and History from 7\% to 38\%.
Final Place and Partner scores are both 55\% (\cref{tab:ablations}).
We attribute this to its shared retention factor, which couples all channels in a head: preserving an old fact constrains how the head incorporates the current screen.
\Cref{sec:keep} tests independent channels in GDN-2 by editing its retention and erasure.

\section{Long-context behavior and recurrent state}
\label{sec:analysis}

\subsection{Recall over long histories}
\label{sec:results}
\label{sec:exp:stage1}
\label{sec:exp:stage2}

\begin{figure}[t]
\centering
\includegraphics[width=0.8\columnwidth]{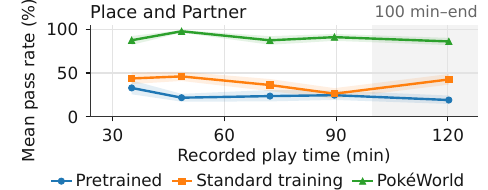}
\caption{\textbf{Memory performance throughout the game.}
Mean of Place and Partner pass rates by time into the playthrough (20-min bins; the final bin covers 100\,min--end; three seeds).
Each test builds memory from the full preceding recording, up to 3.7\,h.
Bands: 95\% intervals.
Separate test types: \cref{fig:gametime_detail}.}
\label{fig:gametime}
\end{figure}

\ours maintains a mean Place and Partner pass rate of 86--98\% across play-time bins (\cref{fig:gametime}).
It recalls the correct partner in 92\% of rollouts after 2--3\,min out of view and 79\% after 3--6\,min, compared with 30\% and 40\% for standard training (\cref{tab:span}).
\Cref{app:results} reports detailed results, and \cref{app:gallery} shows example rollouts.

\subsection{Localizing facts to individual heads}
\label{sec:weights}
\label{sec:stored}

To locate facts in recurrent state, we use \emph{transplants}, which copy some part of the state from a playthrough that differs in one fact~\cite{vig2020causal,meng2022rome}, and \emph{erasures}, which set some part of the state to zero.
We grade their effects on held-out closed-loop rollouts with \bench's graders (\cref{app:analysis}).

\begin{figure}[t]
\centering
\includegraphics[width=0.85\columnwidth]{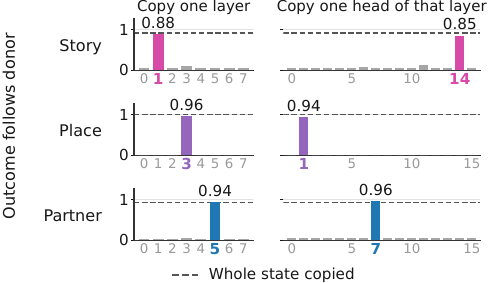}
\caption{\textbf{Localizing facts by state transplantation.}
We copy state from a donor playthrough with a different fact, such as its partner.
Bars show how often the outcome becomes the donor's after copying one layer (left), then one head of that layer (right).
Only one layer and one head (colored) change the outcome.
The dashed line copies the whole state.
}
\label{fig:heads}
\end{figure}

The weights contain game rules and the appearance of locations (\cref{app:analysis}), and recurrent state carries facts that vary across playthroughs.
For each of the three studied facts, transplanting one head changes the generated outcome as reliably as transplanting the whole state (\cref{fig:heads}).
A single head is responsible for each fact.
Transplanting other heads has no such effect.
Erasing each head also disrupts its fact while preserving the others (\cref{fig:ko}).
On the battles used for these interventions, erasing the partner head reduces correct generation from 97\% to 35\% (\cref{tab:an_numbers}).
A second stateful-training run from the same pretrained model localizes place and partner to the same heads.

\subsection{Independent retention preserves slow channels}
\label{sec:keep}

\begin{figure}[t]
\centering
\includegraphics[width=0.85\columnwidth]{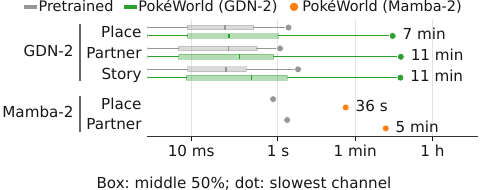}
\caption{\textbf{Retention half-lives.}
Channel half-lives on overworld ticks, excluding erasure.
Boxes show the middle 50\% of channels, whiskers the range above 1\,ms, and dots the slowest channel (Mamba-2: one factor per head).}
\label{fig:an_clock}
\end{figure}

We measure each channel's retention \emph{half-life}: excluding erasure, channel $c$ retains $\prod_i \alpha_{i,c}$ of its content per tick under \cref{eq:gdn}.
During stateful training, one channel in each fact head develops a much longer retention half-life.
On overworld ticks, the half-life grows from 1--3\,s in the pretrained model to 7--11\,min in \ours, whereas standard training on the same data leaves it largely unchanged (\cref{tab:halflife,tab:keepuse}).
Most other channels forget within a second and keep processing the current screen (\cref{fig:an_clock}).

\begin{figure}[t]
\centering
\includegraphics[width=0.85\columnwidth]{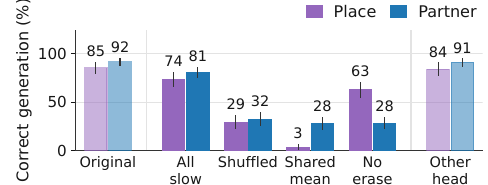}
\caption{\textbf{Retention edits and generation.}
Generation of the stateful-training model after retention edits while facts are hidden: place, 108 battles; partner, 180 battles with 10--60\,s gaps; three seeds.
All slow / shared mean use the slowest / mean factor for every channel.
Faint bars: unchanged retention and shared-mean edits to another head.}
\label{fig:an_edits}
\end{figure}

To test whether the slow channel preserves the fact, we replace all retention factors in the place head with their mean during battles.
Correct returns in 108 battles fall from 85\% to 3\%.
The same manipulation in the partner head, or removing its erase term in \cref{eq:gdn}, reduces correct partner generation in 180 battles from 92\% to 28\% (\cref{fig:an_edits}).
Mamba-2 ties its shared retention factor to writing and has no separate erase term.
Its heads that retain a fact almost cease writing (\cref{app:updaterule}).

These memories are refreshed during play: the partner appears in every battle, and 97\% of battles begin within 6\,min of the previous one.
For the stranger in \cref{fig:teaser}, later story observations refresh the story head repeatedly over the 93\,min since the first meeting.
These updates let minute-scale retention support hour-scale decisions (\cref{app:longgap}).

\subsection{Supervision for using stored facts}
\label{sec:use}

Linear \emph{probes} test whether a fact can be decoded from a layer's output~\cite{hewitt2019control}.
The model trained without hidden answers (\cref{tab:ablations}a) develops the same slow partner head as \ours (\cref{tab:keepuse}).
A probe decodes the partner from layer 3 with 83\% accuracy, compared with 28\% from the screen alone, but generation is correct in only 36\% of tests.
Transplanting the head also leaves the output unchanged.
Hidden-answer training makes this stored information affect generation: it trains recall of stored facts where recent inputs are insufficient (\cref{sec:exams}).

History-pair practice changes the use of story state (\cref{sec:practice}).
A linear probe of the story head already separates the histories in 91--94\% of held-out pairs across the stateful-training model, the model practiced without pairs and \ours, yet the first two fail to generate different outcomes.
Only \ours reliably acts on the distinction.
Moving its story head toward the other history's state switches the decision (\cref{fig:reader}a).
Transplanting the weights of \ours's blocks 0--4 into the model practiced without pairs raises History to 85\%, whereas blocks 5--7 leave it at 0\% (\cref{fig:reader}b).
\section{Limitations and conclusion}
\label{sec:conclusion}

\paragraph{Limitations.}
We study one game, from its start to the first gym badge, and initialize each test from recorded history.
Training uses program-state annotations, which require an instrumented game.
At test time the model receives only frames and inputs.
We do not grade unrestricted free play.
Once a long rollout diverges from the recording, it can no longer be graded against the recorded continuation.

\paragraph{Conclusion.}
We presented \ours, a training recipe that makes a video world model learn the logic of an hours-long role-playing game.
Stateful training teaches the model to keep facts that have left the screen, and paired rollout training teaches it how to use them.
With both stages, partner recall rises from 31\% to 91\% and history-dependent decisions from 1\% to 86\% compared with the standard-training model on the same data and training ticks.
Our analysis locates each fact in a single head of the recurrent state and shows that storing a fact and using it must both be trained.
The result is a world model that can be played from the start of the game to the first gym badge, with events aligned with what the player did before (videos on the project page).
The models, the training and evaluation code, the gameplay recordings and the benchmark specifications are available on the project page.

{
    \small
    \bibliographystyle{ieeenat_fullname}
    \bibliography{main}
}
\clearpage
\setcounter{page}{1}
\maketitlesupplementary
\appendix
\crefalias{section}{appendix}\crefalias{subsection}{subappendix}\crefalias{subsubsection}{subsubappendix}
\setcounter{figure}{0}\setcounter{table}{0}\setcounter{equation}{0}\setcounter{algofloat}{0}
\renewcommand{\thefigure}{S\arabic{figure}}\renewcommand{\theHfigure}{S\arabic{figure}}
\renewcommand{\thetable}{S\arabic{table}}\renewcommand{\theHtable}{S\arabic{table}}
\renewcommand{\theequation}{S\arabic{equation}}\renewcommand{\theHequation}{S\arabic{equation}}
\renewcommand{\thealgofloat}{S\arabic{algofloat}}\renewcommand{\theHalgofloat}{S\arabic{algofloat}}
\raggedbottom
\setlength{\textfloatsep}{13pt plus 2pt minus 3pt}\setlength{\dbltextfloatsep}{13pt plus 2pt minus 3pt}\setlength{\floatsep}{9pt plus 2pt minus 2pt}\setlength{\intextsep}{9pt plus 2pt minus 2pt}
\setcounter{topnumber}{3}
\setcounter{bottomnumber}{2}
\setcounter{totalnumber}{5}
\setcounter{dbltopnumber}{3}
\renewcommand{\topfraction}{0.9}
\renewcommand{\bottomfraction}{0.8}
\renewcommand{\textfraction}{0.07}
\renewcommand{\dbltopfraction}{0.9}
\makeatletter
\setlength{\@fptop}{0pt}
\setlength{\@dblfptop}{0pt}
\setlength{\@fpsep}{16pt}
\setlength{\@dblfpsep}{16pt}
\makeatother

\cref{app:game,app:data} describe the game and datasets, with game terms defined in \cref{tab:glossary}.
Evaluation details and training diagnostics appear in \cref{app:benchmark,app:diagnosis}; training procedures and pseudocode are in \cref{app:training,alg:memory,alg:decision}.
\cref{app:results,app:analysis} give detailed benchmark results and recurrent-state analyses.
Qualitative examples and failure cases are in \cref{app:gallery,app:failures}.

\medskip
\noindent\textbf{Contents}\par\smallskip
\noindent\begin{tabular*}{\columnwidth}{@{}l@{\extracolsep{\fill}}r@{}}
\ref{app:game}.\enspace The game & \pageref{app:game} \\
\ref{app:data}.\enspace Data & \pageref{app:data} \\
\ref{app:benchmark}.\enspace Evaluation details & \pageref{app:benchmark} \\
\ref{app:diagnosis}.\enspace Evidence for the training diagnosis & \pageref{app:diagnosis} \\
\ref{app:training}.\enspace Training details & \pageref{app:training} \\
\ref{app:results}.\enspace Detailed benchmark results & \pageref{app:results} \\
\ref{app:analysis}.\enspace Recurrent-state analysis & \pageref{app:analysis} \\
\ref{app:gallery}.\enspace Qualitative examples & \pageref{app:gallery} \\
\ref{app:failures}.\enspace Failure cases & \pageref{app:failures} \\
\end{tabular*}

\section{The game}
\label{app:game}

\begin{figure}[!htbp]
\centering
\includegraphics[width=\columnwidth]{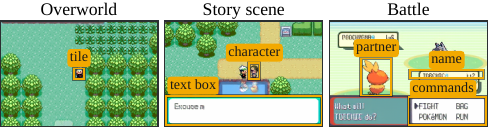}
\caption{\textbf{Screen contexts and grader inputs} (recorded frames).
Graders read the player's tile in the overworld, the text box and speaker in a story scene, and the partner, its name and the command menu in battle.}
\label{fig:contexts}
\end{figure}

\paragraph{Genre.}
\game (2004) is a top-down role-playing game for a handheld console.
The screen ($240\times160$ pixels, 60 frames per second) shows three contexts (\cref{fig:contexts}).
In the \emph{overworld}, the player walks through towns, routes, forests and buildings on a grid of $16\times16$-pixel tiles.
The camera follows from above, keeping the player at the center as the map scrolls.
\emph{Battles} use a separate screen where two Pokémon face each other and the player selects commands from a menu.
A \emph{trainer battle} begins when another character sees the player; a \emph{wild battle} begins at random while the player walks in tall grass.
Other \emph{menus} open over the overworld (the team, item bag, profile and settings) or within battles.
Characters speak through a \emph{text box} at the bottom of the screen, one dialogue line at a time.
The game also has a scripted story, whose progress the program stores in \emph{story variables}.
When the player reaches a location with the required story variables, characters approach, speak, battle or give items, and the variables update.

\begin{table}[!tbp]
\centering
\caption{\textbf{Game terms} used in the paper.}
\label{tab:glossary}
\small
\renewcommand{\arraystretch}{1.18}
\begin{tabularx}{\columnwidth}{@{}P{2.4cm}L@{}}
\toprule
Term & Meaning \\
\midrule
Team (party) & the up to six Pokémon the player carries \\
Partner (starter) & one of three Pokémon offered at the start; it shapes the rest of the game \\
Evolved form & the form a Pokémon changes into at a set level, with a new name and look \\
Rival & the neighbor's child, who meets and battles the player during the story \\
Gym badge & the reward for defeating a city's strongest character; the first one is our scope's end \\
Screen fade & the screen goes dark while the player passes a door, stairs or a cave entrance \\
Tick & one latent, four frames (1/15 s) \\
\bottomrule
\end{tabularx}
\end{table}

\paragraph{Scope and story scenes.}
Our scope runs from a new game to the first gym badge: two towns, two cities, four routes and a forest.
The sixteen story scenes and their events are listed in \cref{tab:scenes}.

\begin{table}[!htbp]
\centering
\caption{\textbf{Story scenes from a new game to the first badge.}
\emph{Items} counts event-start tests across the nine held-out playthroughs.
Optional scenes occur in fewer playthroughs.}
\label{tab:scenes}
\footnotesize
\setlength{\tabcolsep}{4pt}
\renewcommand{\arraystretch}{1.08}
\begin{tabularx}{\columnwidth}{@{}P{2.0cm}Lr@{}}
\toprule
Scene & What happens & Items \\
\midrule
Arrival & stepping off the moving truck, the mother greets the player & 9 \\
Wall clock & setting the wall clock in the new room & 9 \\
TV report & the mother calls the player to a TV report about the father & 9 \\
Rival's mother & the neighbor (the rival's mother) greets the new arrival & 9 \\
Meeting the rival & meeting the rival in her room & 9 \\
Cry for help & a professor cries for help on the first route & 9 \\
Rescue battle & the player chooses a Pokémon from the professor's bag and battles & 9 \\
Rival's battle & the rival's first battle & 9 \\
Rival in town & the rival waits in the second town & 9 \\
Pokédex & the professor hands over the Pokédex & 9 \\
Rival in the lab & talking to the rival in the professor's lab (optional) & 3 \\
Running shoes & the mother hands over running shoes & 9 \\
Walk to the gym & being led to the father's gym (optional) & 2 \\
Father's gym & talking to the father in his gym & 10 \\
The stranger & a stranger approaches the player once in a city & 9 \\
Forest chase & a researcher chased in the forest asks for help & 9 \\
\midrule
total & & 132 \\
\bottomrule
\end{tabularx}
\end{table}

\section{Data}
\label{app:data}

\paragraph{Pretraining corpus.}
We use two corpora within the start-to-first-badge scope: a pretraining corpus of 7.6M ticks for all backbones, and whole playthroughs for the recipe.
In the pretraining corpus, approximately 53\% of frames come from repeated targeted behaviors, including battles and menu use; 35\% come from several playthroughs and 11\% from tours of the maps.
The repetition supplies common transitions but does not preserve a continuous history across the independently sampled training clips.

\paragraph{Playthroughs for the recipe.}
Stateful training and paired rollout training use 61 scripted playthroughs and 12 human playthroughs.
Up to the first badge the game's story is linear, so the scripted playthroughs pass the same story scenes in the same order (\cref{tab:scenes}).
Everything between the scenes varies: the script chooses which maps and buildings the player visits, which trainers it fights, and how often it shops, heals, opens menus, idles and walks in tall grass, so routes, wild battles and battle outcomes differ, and a playthrough takes 1.5 to 3.8\,h.
The scripted training data contain 32.0M frames (8.0M ticks, 148\,h of play); the human data contain 3.4M frames (0.85M ticks, 16\,h).
We sample human play at three times its share of the data.
\bench uses nine additional scripted playthroughs (three per partner; 1{,}258 minutes).
They are excluded from every form of training, including hidden-answer windows, practice windows and history pairs.

\paragraph{Program state and determinism.}
For each frame, we read the program state from emulator memory: the map and the tile and facing direction of the player and of every character; the story variables; the team (species, level and status of each Pokémon); the battle and menu state; and the contents of the text box.
The register readout of \cref{sec:registers} uses 88 of these fields (location 12, story progress 33, characters 15, controls 5, team 13, battle 10).
Replay from a saved state reproduces the full game state bit-exactly, including across machines.

\paragraph{Latents.}
The Wan~2.2 VAE encodes four frames into a $48\times10\times15$ latent, one tick.
We decode latents into frames with a small temporal decoder, TAEHV~{\backrefsetup{disable}\cite{boerbohan2025taehv}}, fine-tuned on frames of our training data, both for grading and for the generated frames shown in our figures.
Grading decodes the real recording in the same way.

\paragraph{Release.}
We will release the trained models, the code for training and evaluation, and the test specifications with their input logs and state labels.
Frames are not distributed; a script regenerates them bit-exactly from the reader's own copy of the game.

\section{Evaluation details}
\label{app:benchmark}
This section defines the tests and every column in the main and supplementary result tables.
The same graders and aggregation rules apply to all models.
\Cref{tab:families} lists the tests of each family under the column names of \cref{tab:main}; Door and Map are diagnostics that appear only in the appendix tables.
\Cref{fig:ask_control,fig:ask_persistence,fig:ask_events} show, with recorded frames, what each test in \cref{tab:families} asks; a test that passes when nothing appears on screen is shown beside its counterpart.

\subsection{Protocol and scoring}
\label{app:scoring}
Every model is initialized from the recorded history, then generates each test in closed loop under the prescribed inputs.
We use three seeds per test; each (playthrough, test, seed) has a fixed noise draw shared across models.
Most columns report the percentage of passing rollouts over all tests and seeds.
Branch and History instead average over groups, so that the most frequent kind of test does not dominate: Branch averages its three input contexts, and History averages its story scenes after pooling all pairs from the same scene.
False reports the rate of forbidden starts, so lower is better.
All 95\% intervals are bootstrap intervals over the tests, keeping each test's three seeds together; for No replay, On time and False, the tests of one story scene are kept together as well.
Table captions use 2{,}000 resamples and figure bands 1{,}000.
For FVD, we extract I3D features from the first 16 ticks of the seed-0 rollout of each test with recorded inputs (2{,}387 clips) and compare them with the corresponding recorded windows.

\begin{table*}[tp]
\centering
\caption{\textbf{Tests in \bench}, by family and table column.
Tests are generated by rule from nine held-out playthroughs and evaluated with three noise seeds each.
Persistence tests begin while the answer is off screen (\cref{sec:validity}).
$^\ast$Diagnostics, reported only in the appendix tables.}
\label{tab:families}
\small
\setlength{\tabcolsep}{5pt}
\renewcommand{\arraystretch}{1.08}
\begin{tabularx}{\textwidth}{@{}P{3.1cm}P{1.4cm}P{4.3cm}Lr@{}}
\toprule
Question & Column & Test & Passes when & Items \\
\midrule
\multirow{5}{=}{\textbf{Control:} does the world change as the inputs say?}
 & Effective & an input with an effect             & the effect appears on time                                    & 179 \\
 & Ignored   & an input the game ignores           & no text box appears                                           & 360 \\
 & Branch    & counterfactual inputs at one moment & the outcome of the given input, not of the alternatives       & 874 \\
 & Door$^\ast$ & a door                            & it leads to its destination                                   & 107 \\
 & Map$^\ast$  & a minute of play                  & no impossible movement, and enough of the map visited         & 36 \\
\midrule
\multirow{3}{=}{\textbf{Persistence:} does what leaves the screen stay as it was?}
 & Place     & place, after a battle, menu or screen fade & the player is back on the exact tile                   & 413 \\
 & Partner   & the partner in battle or the team menu     & the right one appears, by name and image               & 451 \\
 & No replay & an event that is over, on returning        & it does not replay                                     & 458 \\
\midrule
\multirow{3}{=}{\textbf{Events:} does the story unfold as its history dictates?}
 & On time   & a story event whose conditions are met    & it starts on time (within $\pm16$ ticks), with its character present & 132 \\
 & False     & a story event the state forbids           & it does not start                                       & 231 \\
 & History   & the same screen and inputs, two histories & each continues as its own history dictates              & 133 \\
\bottomrule
\end{tabularx}
\end{table*}

\begin{figure*}[tp]
\centering
\includegraphics{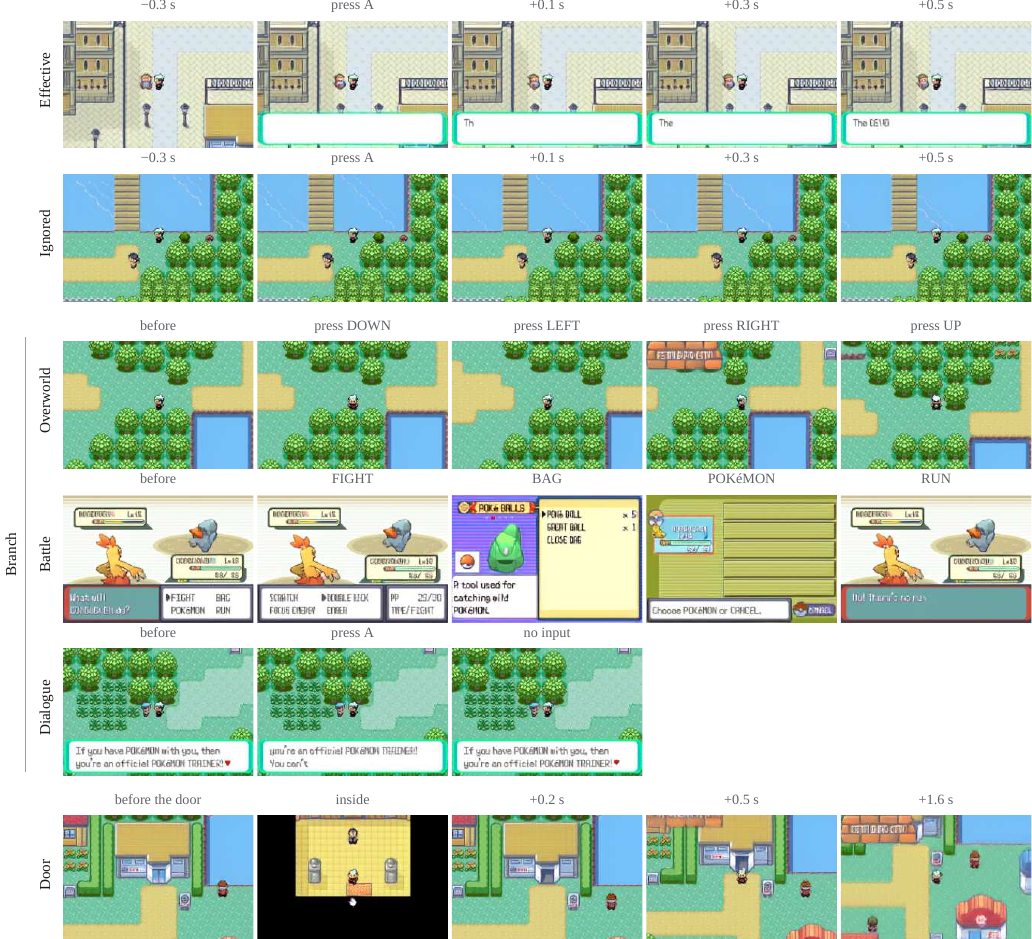}
\caption{\textbf{What Control asks} (recorded frames).
\emph{Effective} and \emph{Ignored}: A presses in the overworld; the first opens a text box, the second changes nothing.
\emph{Branch}: one moment and the recorded outcome of each alternative input, in the overworld, the battle menu and at a fully printed dialogue line.
\emph{Door}: the map before the door, the room inside and the way out.}
\label{fig:ask_control}
\end{figure*}

\subsection{Control: responses to inputs}
\label{app:items}
\paragraph{Effective and Ignored.}
Both use A presses recorded in the overworld.
An Effective test passes when a text box opens within $\pm8$ ticks (0.53\,s) of its recorded onset (179 tests).
An Ignored test passes when no text box appears between the press and the end of the window (360 tests).

\paragraph{Branch.}
We restore the game at moments when it waits for input: a stationary player in the overworld, the battle command menu or a fully printed dialogue line.
From each moment, we record the outcomes of four alternative inputs (two for a dialogue line) and keep the moments whose outcomes differ.
This gives 874 tests: 640 in the overworld, 136 in battle and 98 in dialogue.
To grade a rollout, we compare its frames at fixed ticks with the recorded outcome of each alternative, using only the image regions where the alternatives differ (mean absolute difference over $4\times4$-pixel cells).
The rollout passes when it is at least twice as close to the outcome of the given input as to that of any other alternative.
Branch averages the pass rates of the three contexts.

\paragraph{Door.}
The 107 door tests use interiors that appear once within our scope.
After the player exits, the generated map and tile must match the recording on most of the graded ticks, as for Place below.

\paragraph{Map.}
Each held-out playthrough supplies four one-minute rollouts, started 15, 35, 55 and 75\% of the way through (36 tests).
A rollout passes when it shows no wall crossing, invalid map transition or impossible jump, and visits at least half as many distinct tiles as the recording, so that standing still does not pass.
Dark frames, text boxes and frames that fit no place or two places are skipped.
This is a diagnostic: after a rollout drifts, the recorded inputs may no longer suit its state.

\begin{figure*}[tp]
\centering
\includegraphics{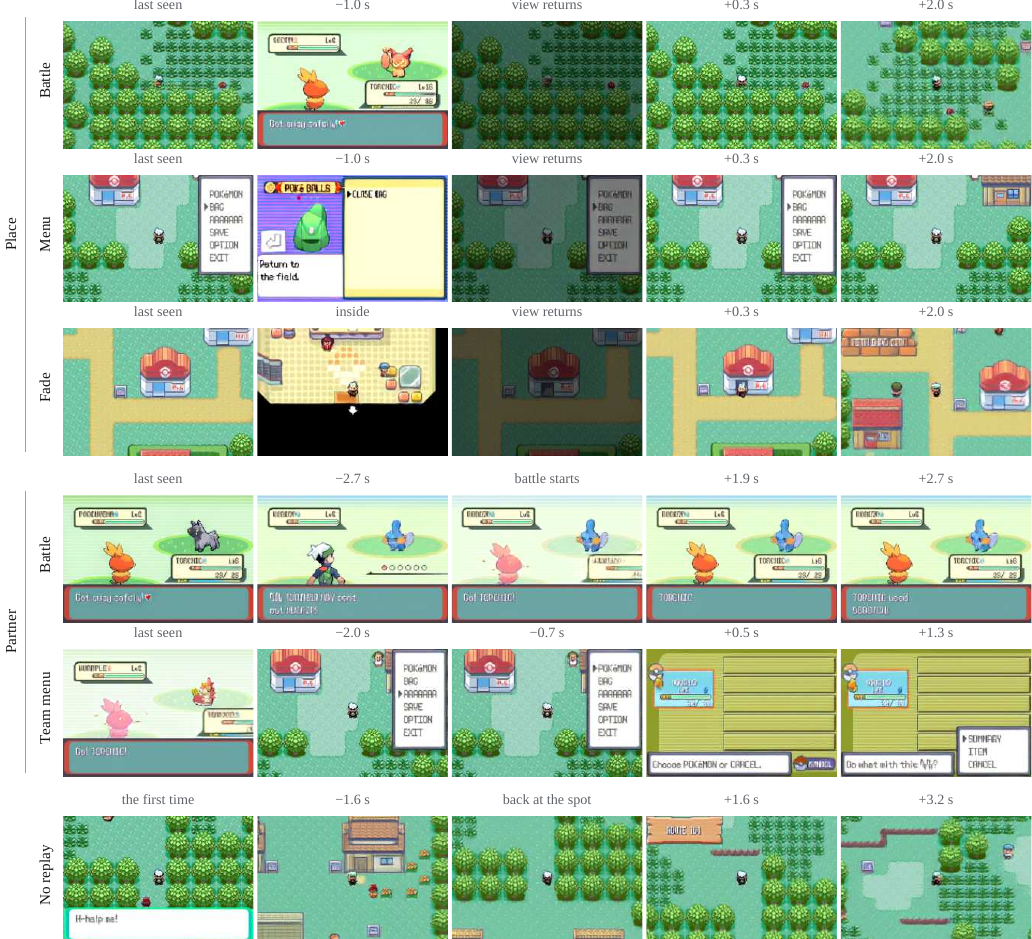}
\caption{\textbf{What Persistence asks} (recorded frames).
Each row starts from the last time the answer was on screen.
\emph{Place}: a battle, a menu or a screen fade hides the map, and the player must return to the same tile.
\emph{Partner}: the partner at the next battle start or in the team menu.
\emph{No replay}: a finished event must not happen again when the player returns to its spot.}
\label{fig:ask_persistence}
\end{figure*}

\subsection{Persistence: facts that leave the screen}
\label{app:persistence}
\paragraph{Place.}
The 413 tests cover returns after battles (350), menus (19) and screen fades (44).
Rollouts begin while the map is hidden.
A pass requires the correct map and the exact player tile on more than half of the graded ticks after the map reappears, at which the recorded player stands still.

\paragraph{Partner.}
The 451 tests cover battle starts (439) and team-menu openings (12).
For battle starts, rollouts begin 96 ticks before the reveal.
The grader reads ticks 8--47 after the battle starts, retaining frames with a readable name box.
It takes the most frequent readable name and sprite identity separately; both must match the expected species.
Each vote requires at least two agreeing frames, and a tie fails.
Team-menu tests use offsets 4, 6, 8, 10 and 12 ticks after opening, with the same voting rule.
We include these tests only when the team contents have not changed since the previous opening.
Levels and status are not graded.

\paragraph{No replay.}
The 458 tests return to a scene after it has ended.
A pass requires that none of the scene's dialogue recurs in the generated window.
When the recording shows no text, any generated text box counts as a replay; otherwise the line matcher separates the finished scene's lines from other dialogue.

\begin{figure*}[tp]
\centering
\includegraphics{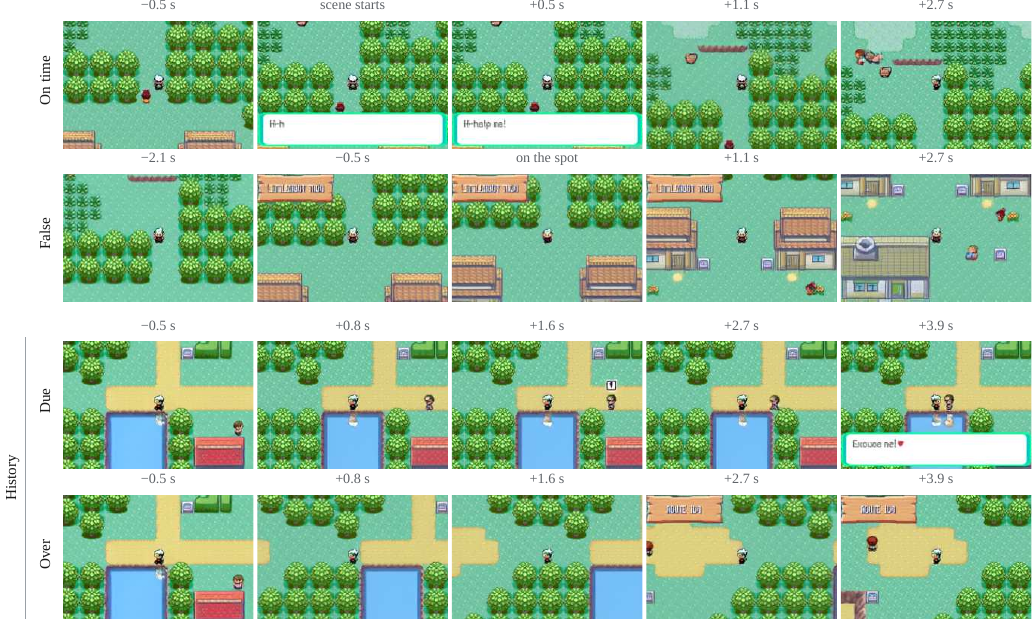}
\caption{\textbf{What Events asks} (recorded frames).
\emph{On time}: a story scene whose conditions are met starts on time, with its character.
\emph{False}: a scene that the story state forbids must not start.
\emph{History}: the same screen and inputs after two histories; the stranger approaches only where his scene is due.}
\label{fig:ask_events}
\end{figure*}

\subsection{Events: starts conditioned on history}
\paragraph{On time.}
These tests use the occurrences of each scene in the held-out playthroughs (132; \cref{tab:scenes}).
The line matcher finds the scene's first dialogue in the recorded and in the generated frames.
A test passes when the two onsets are within $\pm16$ ticks (1.07\,s) and, if the recording shows the speaking character next to the player, the generated frames also show a character there within eight ticks of the onset.
A scene that never starts fails.
Varying the onset tolerance from $\pm0.5$ to $\pm3.2$\,s changes \ours's On time score by at most 0.3 points.

\paragraph{False.}
In these 231 tests the player reaches the place where a scene starts before the story state allows it (No replay returns after the scene is over).
A false start is any of the scene's dialogue in the generated window, read by the line matcher; the column reports their percentage, so lower is better.

\paragraph{History.}
Each of the 133 pairs has the same screen just before the trigger and the same rollout inputs, but different earlier events that require different outcomes.
The pair grader compares the generated latents with the two recorded outcomes on the cells where those outcomes differ.
A pair passes when both generated continuations are closer to their own history's outcome than to the other.
The score averages pass rates within each scene, then weights the scenes equally.
Pooling all 133 pairs instead gives 75\% for \ours, 1.8\% for the standard-training model, 8.0\% for the stateful-training model and 0.5\% for practice without pairs.
The selection checks in \cref{app:validity} exclude pairs answerable from recent screens or inputs alone.

\subsection{Test coverage}
\renewcommand{\textfraction}{0.3}
\begin{table}[!htbp]
\centering
\caption{\textbf{Tests per held-out playthrough}, grouped by partner.
\emph{Min} is the play time in minutes.
Each playthrough also has 20 Effective tests (19 in one), 40 Ignored tests and four Map rollouts.}
\label{tab:counts}
\footnotesize
\setlength{\tabcolsep}{2.6pt}
\begin{tabular}{@{}lrrrrrrrr@{}}
\toprule
 & & \multicolumn{2}{c}{Control} & \multicolumn{3}{c}{Persistence} & \multicolumn{2}{c}{Events} \\
\cmidrule(lr){3-4} \cmidrule(lr){5-7} \cmidrule(lr){8-9}
 & Min & Branch & Door & Place & Partner & \shortstack[r]{No\\replay} & \shortstack[r]{On\\time} & False \\
\midrule
\multicolumn{9}{@{}l}{\emph{Partner: Torchic}} \\
1 & 131.7 & 88 & 5 & 79 & 77 & 44 & 14 & 33 \\
4 & 126.5 & 90 & 10 & 85 & 93 & 43 & 15 & 27 \\
5 & 110.6 & 100 & 14 & 37 & 42 & 49 & 15 & 20 \\
\multicolumn{9}{@{}l}{\emph{Partner: Mudkip}} \\
2 & 126.4 & 100 & 7 & 36 & 48 & 48 & 15 & 19 \\
6 & 123.5 & 94 & 17 & 33 & 35 & 62 & 14 & 21 \\
7 & 110.4 & 102 & 15 & 47 & 57 & 36 & 14 & 43 \\
\multicolumn{9}{@{}l}{\emph{Partner: Treecko}} \\
3 & 225.7 & 106 & 12 & 25 & 25 & 64 & 14 & 20 \\
8 & 115.0 & 100 & 13 & 31 & 42 & 57 & 16 & 24 \\
9 & 187.9 & 94 & 14 & 40 & 32 & 55 & 15 & 24 \\
\midrule
all & 1257.8 & 874 & 107 & 413 & 451 & 458 & 132 & 231 \\
\bottomrule
\end{tabular}
\end{table}
\Cref{tab:counts} gives test counts for each held-out playthrough.
A memory gap is the number of ticks since the answer was last on screen.
The median and 90th percentile are 221 / 588 for Place, 73 / 514 for Door and 234 / 416 for Partner.

\subsection{Graders and their validation}
\label{app:graders}
Six graders turn generated frames into the outcomes that the tests check (\cref{tab:graders}).
They read only generated frames.

\begin{table}[tb]%
\centering
\caption{\textbf{Graders} and the table columns that use them.}
\label{tab:graders}
\footnotesize
\setlength{\tabcolsep}{3pt}
\renewcommand{\arraystretch}{1.1}
\begin{tabularx}{\columnwidth}{@{}P{1.7cm}LP{1.75cm}@{}}
\toprule
Grader & What it reads & Columns \\
\midrule
Localizer & the map and the player's tile, by matching the frame to background atlases built from the recordings & Place, Door, Map \\
Line matcher & whether a text box is shown, and which of the dialogue lines in our scope it shows & Effective, Ignored, No replay, On time, False \\
Character detector & a character on each tile next to the player (a small CNN) & On time \\
Pokémon reader & the partner's name and sprite, by nearest exemplar over the species in our scope & Partner \\
Branch grader & the distance to each alternative's recorded outcome, on cells where the outcomes differ & Branch \\
Pair grader & the distance of the generated latents to both histories' recorded outcomes, on cells where they differ & History \\
\bottomrule
\end{tabularx}
\end{table}

On held-out recordings, the localizer finds the exact tile in 99.5\% of 2{,}805 frames, the character detector has precision and recall of 0.99, and the Pokémon reader is correct on all 441 frames of 147 battle starts.
Every grader passes every test on the real recording.
For Place and Door, the localizer has no reject option: a blurred or wrong frame is still assigned its nearest map and tile, so such a frame usually fails Place and Door.

We validated the graders with human labels on 150 generated rollouts, 25 per grader, sampled from the three pretrained models and \ours with balanced grader verdicts.
Annotators saw the recorded and generated rollouts but were blind to model identity and grader verdict.
Of 137 cases with a clear answer, 134 (98\%) agreed with the grader: 25 of 25 pairs, 23 of 23 speakers, 21 of 22 branches, 23 of 24 places, 17 of 18 scene starts and 25 of 25 Pokémon.

\subsection{Validity checks}
\label{app:validity}
We fit logistic regressions with balanced classes to predict outcomes from either the screen before a test (V1) or its inputs alone (V2), leaving one playthrough out (\cref{tab:shortcut}).
These classifiers predict most story outcomes in natural play, motivating the use of history pairs to test decisions from memory.

\begin{table}[!htbp]
\centering
\caption{\textbf{What the screen or the inputs alone predict} (balanced accuracy, chance 0.5).}
\label{tab:shortcut}
\small
\begin{tabular}{@{}lcc@{}}
\toprule
family & V1: screen & V2: inputs \\
\midrule
event logic, all negatives & 0.91 & 0.94 \\
\quad false start / replay & 0.93 / 0.90 & 0.95 / 0.94 \\
\bottomrule
\end{tabular}
\end{table}
For history pairs, we first require identical inputs over the rollout window, retaining 188 of 313 candidates.
We keep a scene only if it has at least ten pairs and none of five screen-only classifiers predicts its outcomes better than chance (at 95\% confidence, corrected for the five classifiers).
Four classifiers are ridge regressions on summaries of recent ticks; the fifth uses nearest neighbors.
Each leaves one playthrough out.
These checks retain 133 pairs from eligible scenes.
Candidates with screen-predictable outcomes or too few pairs are excluded.
Selection is performed before comparing model scores.

\renewcommand{\textfraction}{0.07}%
\section{Evidence for the training diagnosis}
\label{app:diagnosis}
We measure the frequency of memory-dependent predictions, their share of the loss and the difference between continuing and initiating an event (\cref{sec:why}).

\paragraph{How often memory is needed.}
We count ticks that reveal content last visible at least 8 ticks earlier and hidden in between.
These are returns after a battle, menu or screen fade (0.12\% of the ticks of the 73 training playthroughs), returns to a map (0.10\%), the partner at battle start (0.04\%) and places changed by the story (0.02\%).
A tick can fall into more than one category, so together they account for 17{,}305 of 8{,}846{,}189 ticks (0.20\%).

\paragraph{How much of the loss memory can reduce.}
On 9 training playthroughs, we evaluate the flow loss over windows of 32 recorded ticks.
Each window is evaluated twice with the same noise, initializing memory from either the preceding 384 ticks or the last 16 ticks (about one second).
\Cref{tab:lossshare} gives the relative loss reduction for evenly spaced windows and for the memory-dependent ticks defined above.

\begin{table}[!htbp]
\centering
\caption{\textbf{Loss reduction with more history.}
The comparison uses 384 ticks versus one second of memory with the same noise, on 2{,}304 evenly spaced ticks and 218 memory-dependent ticks from 9 training playthroughs.}
\label{tab:lossshare}
\small
\begin{tabular}{@{}lcc@{}}
\toprule
Model & All ticks & Needing memory \\
\midrule
Pretrained & 0.8\% & 5.4\% \\
Standard training & 3.3\% & 4.2\% \\
Stateful training & 4.7\% & 31.7\% \\
\ours & 4.7\% & 29.9\% \\
\bottomrule
\end{tabular}
\end{table}

\paragraph{Continuations versus onsets from recorded context.}
We generate one step at a time from recorded history over seven story scenes in 12 playthroughs, using 8 seeds.
A changed latent cell counts as produced if the generated value is closer to the new frame than to the previous one.
The standard-training model produces 99.8\% of changes already under way and 99.5\% of text boxes opened by a press, but only 73\% of new scripted changes, such as a character first walking toward the player or a door opening.
The pretrained model, which has not seen these playthroughs, scores 95.5\%, 31\% and 44\%, respectively.

\section{Training details}
\label{app:training}
The recipe begins from the pretrained backbone and adds stateful training followed by paired rollout training.
We first specify the shared network and loss, then give the two update procedures and the conditions used in the ablations.
\Cref{tab:hparams} collects the architecture, schedules and compute budgets.

\subsection{Network, loss and state updates}
\paragraph{Backbone and frame loss.}
GDN-2's eight blocks scan each frame's 150 tokens in raster order.
Each block has 16 heads; their matrix states together form $h_t$ (\cref{eq:gdn}).
Under standard training, the model predicts each frame from the state built on preceding recorded frames.
These frames enter the state at their sampled noise levels, with a randomly chosen prefix kept clean.
With ${z_\sigma = (1-\sigma)\,x_t + \sigma\epsilon}$, the model minimizes the rectified-flow loss
\begin{equation}
\ell_\theta(x_t \mid h_t, a_t) = \mathbb{E}_{\sigma, \epsilon}\big\| v_\theta(z_\sigma, \sigma; h_t, a_t) - (\epsilon - x_t)\big\|^2.
\label{eq:loss}
\end{equation}

\paragraph{Generation and state updates.}
At test time, each tick uses three passes of the same network (\cref{eq:model}).
Two denoising passes ($\sigma = 1 \to 0.75 \to 0$) read $h_t$ without changing it.
A final pass processes the completed frame at noise level zero to produce $h_{t+1}$.
Stateful training predicts flow velocity and updates state in one pass over each window.
Frames enter at their sampled noise levels, so frames in $R$ enter only at $\sigma \ge \sigma_{\min}$.
The state passed to the next window comes from a second pass over the clean recorded frames, without gradient.
In paired rollout training, generated frames update the rollout state (\cref{eq:dec}).
To evaluate the loss on the recorded frame $x_t$, we branch from $\hat h_t$ without modifying the rollout state.

\paragraph{Registers and readout.}
The 16 registers follow each frame's 150 tokens in the scan and read and update recurrent state just as frame tokens do.
Frame tokens attend to the previous tick's registers at four depths.
At each read site, an auxiliary head predicts program-state fields from the mean of the register bank.
Its cross-entropy loss includes a field only after that field's value has appeared in the playthrough, with equal weight for the six families: location, story progress, characters, controls, team and battle.
The readout is used only during training.

\begin{table}[!htbp]
\centering
\caption{\textbf{Architecture and training.}}
\label{tab:hparams}
\footnotesize
\setlength{\tabcolsep}{3pt}
\begin{tabularx}{\columnwidth}{@{}P{2.3cm}L@{}}
\toprule
\multicolumn{2}{@{}l}{\emph{Architecture}} \\
GDN-2 & 8 blocks, width 1{,}024, 16 heads with a $128\times128$ state each, state clamp $10^4$; 229M parameters \\
Mamba-2 & 11 blocks, 32 heads of 64, state size 128; 239M parameters \\
window attention & 16 blocks, width 1{,}024, 16 heads; attention within a 48-tick window (3.2\,s), generated in chunks of three ticks; 307M parameters \\
registers & 16 tokens after the 150 tokens of each frame; in blocks 1/3/5/7 (GDN-2) or 2/5/7/10 (Mamba-2), counted from 0, the frame tokens attend (8 heads, width 256) to the previous tick's registers; 4.2M parameters (\ours: 234M in all) \\
readout & a two-layer head on the registers' mean at each read site; 88 categorical fields, loss weight 0.1 \\
\midrule
\multicolumn{2}{@{}l}{\emph{Pretraining (all models)}} \\
data & 7.6M ticks from the pretraining corpus (\cref{app:data}) \\
per update & GDN-2 / Mamba-2: 6{,}144 ticks in clips of 48 to 1{,}536 ticks; window attention: 64 clips of 48 ticks \\
schedule & 120k updates \\
\midrule
\multicolumn{2}{@{}l}{\emph{Stateful training}} \\
data & the 73 training playthroughs (\cref{app:data}) \\
per update & per GPU: the next window of play (up to 1{,}536 ticks, mean 1{,}460) with carried state, and 2 hidden-answer windows (mean 371 ticks, each after a 1{,}536-tick replay) \\
inputs & ignored presses dropped with probability 0.5 \\
schedule & 16k updates on 4 GPUs; NorMuon, learning rate $5\times10^{-5}$ (warm-up 25, no decay), EMA 0.999, bf16 \\
\midrule
\multicolumn{2}{@{}l}{\emph{Paired rollout training}} \\
data & the same playthroughs; practice windows drawn by scene class (scene start 4, later 2; first line of a talk the player starts 1, later line 0.5; history pair 1), pairs capped per scene \\
per update & per GPU: play windows of up to 512 ticks (582 play ticks on average), with the stateful-training objective, and 4 practice windows \\
rollouts & 128 recorded ticks of context, then a self-rollout from the trigger for 64 ticks (median; 22--282), two Euler steps, generated frames detached; memory from the real history: a cached state (refreshed every 12 updates) advanced over the last 1{,}536 ticks without gradient; per-window gradient cap at the running median, noise floor 0.85 \\
schedule & 2k updates on 4 GPUs \\
\midrule
\multicolumn{2}{@{}l}{\emph{Compute}} \\
\ours & stateful training 16k updates, 140.9M training ticks; paired rollout training 2k updates of 5{,}468 ticks (play and practice, all GPUs), 10.9M ticks \\
standard training & the pretrained GDN-2 model continued from 120k to 145k updates on the 73 training playthroughs, 6{,}144 ticks per update, 153.6M ticks (recipe: 151.8M) \\
inference & closed loop at batch 1 on one RTX A6000: \ours 50 ticks/s (3.3$\times$ real time); pretrained GDN-2 / Mamba-2 54 / 50; window attention 11 (0.7$\times$) \\
\bottomrule
\end{tabularx}
\end{table}

\subsection{Stateful training and paired rollout training}
Stateful training advances through continuous play while carrying recurrent state between optimization windows.
It also samples windows in which a previously seen answer must be generated after an absence (\cref{alg:memory}).
Paired rollout training starts from these weights and adds short self-rollouts around scene triggers (\cref{alg:decision}).
Each practice window has three parts.
First, memory is built from the recorded history before the window without gradient, which keeps this long replay affordable: a cached state, refreshed every 12 updates, is advanced over the last 1{,}536 ticks with the current weights (history-pair windows replay their whole history).
Second, the 128 recorded ticks leading to the trigger are processed with gradient, so the loss on the decision also trains how the state is written while the player approaches the trigger.
Third, the model generates the continuation from the trigger in a self-rollout, with the recorded frames as training targets.
Only this third part differs from training on recordings.

\begin{algofloat}[!htbp]
\centering
\footnotesize
\setlength{\tabcolsep}{2pt}
\begin{tabular}{@{}r@{\hspace{5pt}}p{0.92\columnwidth}@{}}
\toprule
\multicolumn{2}{@{}l}{\emph{Per GPU and update} (16k updates, four GPUs)} \\
\midrule
1 & \textbf{Play.} Advance this GPU's walk through a training playthrough by its next window (up to 1{,}536 ticks), from the recurrent state the previous update left (the state carries across windows). \\
2 & \quad \textbf{for} each tick $t$: draw its own noise level $\sigma_t$; if $t \in R$ (it reveals an answer), $\sigma_t \ge \sigma_{\min}$ and $w_t = \lambda$, else $w_t = 1$; drop an ignored press from $a_t$ with probability 0.5 \\
3 & \quad\quad $\ell_t \leftarrow \ell_\theta(x_t \mid h_t, a_t)$; the frame enters $h_{t+1}$ at its noise level \hfill (\cref{eq:mem}) \\
4 & \quad $\mathcal{L}_{\text{read}} \leftarrow$ the readout's cross-entropy on the registers, over the fields already shown in this playthrough. \\
5 & \textbf{Hidden answers.} Draw 2 windows, each around an answer moment, cycling through facts, gaps and what hid the answer. \\
6 & \textbf{for} each: $h \leftarrow$ the recording's last 1{,}536 ticks before it, replayed from an empty state with the current weights (no gradient); train the window with diffusion forcing, its answer frames ($t \in R$) at $\sigma \ge \sigma_{\min}$. \\
7 & \textbf{Step} on $\sum_t w_t\,\ell_t + \gamma\,\mathcal{L}_{\text{read}}$ (NorMuon, learning rate $5\times10^{-5}$; EMA 0.999). \\
\bottomrule
\end{tabular}
\caption{\textbf{One update of stateful training} (\cref{sec:exams}).}
\label{alg:memory}
\end{algofloat}

\begin{algofloat}[!htbp]
\centering
\footnotesize
\setlength{\tabcolsep}{2pt}
\begin{tabular}{@{}r@{\hspace{5pt}}p{0.92\columnwidth}@{}}
\toprule
\multicolumn{2}{@{}l}{\emph{Per GPU and update} (2k updates, four GPUs)} \\
\midrule
1 & \textbf{Play.} Ordinary play in windows of up to 512 ticks as in stateful training, without its extra hidden-answer windows: flow loss $\mathcal{L}_{\text{play}}$. \\
2 & \textbf{History.} Every 12 updates, rebuild with the current weights, and cache, the state 1{,}536 ticks before each practice window of the next 12 updates. \\
3 & \textbf{Draw} 4 practice windows: a class by weight (scene start 4, later 2; first line of a talk the player starts 1, later line 0.5; history pair 1); a scene start or a history pair is followed by its counterpart (the same approach where the scene must not start, or the pair's other history). \\
4 & \textbf{for} each window $w$: $\hat h \leftarrow$ the cached state advanced over the last 1{,}536 recorded ticks without gradient (a history pair: its whole history); advance $\hat h$ over 128 recorded ticks with gradient. \\
5 & \quad \textbf{for} each tick $t$ from the trigger on (median 64 ticks): \\
6 & \quad\quad $\ell_t \leftarrow$ the mean of $\ell_\theta(x_t \mid \hat h_t, a_t)$ on the real frame $x_t$ at noise 1 and at noise $\sigma \sim \mathcal{U}[0.85, 1]$ \\
7 & \quad\quad $\hat x_t \leftarrow$ two Euler steps from noise given $\hat h_t, a_t$ \\
8 & \quad\quad $\hat h_{t+1} \leftarrow U_\theta\big(\hat h_t, \mathrm{sg}(\hat x_t), a_t\big)$ \hfill (\cref{eq:dec}) \\
9 & \quad $\mathcal{L}_{\text{dec}}^{w} \leftarrow \sum_t \ell_t$ plus the window's flow loss with recorded context; cap its gradient norm at the running median of the last 256 windows. \\
10 & \textbf{Step} on $\mathcal{L}_{\text{play}} + \gamma\,\mathcal{L}_{\text{read}} + \sum_w \mathcal{L}_{\text{dec}}^{w}$ (NorMuon, learning rate $5\times10^{-5}$). \\
\bottomrule
\end{tabular}
\caption{\textbf{One update of paired rollout training} (\cref{sec:practice}).}
\label{alg:decision}
\end{algofloat}

\subsection{Checkpoints used for evaluation}
Evaluation uses a uniform average of three checkpoints for each trained model: EMA weights at 14k, 15k and 16k updates for stateful training; raw weights at 1{,}500, 1{,}750 and 2{,}000 for paired rollout training; and EMA weights at 135k, 140k and 145k for the standard-training model.
Pretrained models use the single EMA checkpoint at 120k updates.
We fixed this rule before evaluating paired-rollout ablations.

\subsection{Ablation conditions and results}
\Cref{tab:abl_all} reports every column for the ablations of \cref{tab:ablations}.
Each row changes one ingredient of its stage's full model.
Stateful-training variants start from the pretrained model; paired-rollout variants start from the full stateful-training model.

\begin{table*}[tp]
\centering
\caption{\textbf{Complete ablation results} (\% passed).
Rows as in \cref{tab:ablations}; every column is defined in \cref{app:benchmark}.}
\label{tab:abl_all}
\footnotesize
\setlength{\tabcolsep}{2.4pt}
\begin{tabular}{@{}lrrrrrrrrrrrr@{}}
\toprule
 & \multicolumn{5}{c}{Control} & \multicolumn{3}{c}{Persistence} & \multicolumn{3}{c}{Events} & \\
\cmidrule(lr){2-6} \cmidrule(lr){7-9} \cmidrule(lr){10-12}
Variant & Effective & Ignored & Branch & Door & Map & Place & Partner & No replay & On time & False$\downarrow$ & History & FVD$\downarrow$ \\
\midrule
\multicolumn{13}{@{}l}{\emph{(a) Stateful training: hidden answers and registers (16k updates)}} \\[1pt]
\textbf{Stateful training} & 95.2 & 99.9 & 92.8 & 99.1 & 88.0 & 89.8 & 90.1 & 98.0 & 54.8 & 0.4 & 16.8 & 105.5 \\
no carried memory & 93.8 & 99.9 & 92.6 & 99.7 & 88.9 & 85.2 & 41.0 & 98.8 & 46.5 & 0.0 & 2.1 & 108.3 \\
readout on the state & 94.8 & 100.0 & 92.1 & 97.2 & 85.2 & 89.5 & 52.0 & 95.2 & 54.5 & 1.3 & 8.8 & 106.5 \\
no hidden answers & 94.2 & 99.8 & 92.8 & 96.0 & 88.9 & 60.3 & 35.6 & 96.1 & 66.4 & 1.9 & 3.4 & 103.9 \\
no registers, no readout & 93.8 & 100.0 & 93.0 & 97.8 & 88.9 & 84.0 & 41.4 & 98.2 & 45.7 & 0.0 & 1.1 & 106.3 \\
Mamba-2 backbone & 92.0 & 99.5 & 80.7 & 96.9 & 83.3 & 55.1 & 61.3 & 96.5 & 45.5 & 0.1 & 6.7 & 118.3 \\
\midrule
\multicolumn{13}{@{}l}{\emph{(b) Paired rollout training from (a)'s full model (2k updates)}} \\[1pt]
\textbf{Full recipe} & 95.2 & 100.0 & 93.0 & 98.1 & 84.3 & 92.1 & 91.3 & 97.4 & 96.0 & 0.7 & 85.9 & 100.8 \\
no history pairs & 93.1 & 99.2 & 92.5 & 97.8 & 85.2 & 90.4 & 91.6 & 98.0 & 97.7 & 0.7 & 0.2 & 102.1 \\
recorded context & 92.9 & 100.0 & 92.0 & 98.4 & 86.1 & 90.2 & 91.1 & 98.3 & 82.3 & 0.3 & 68.1 & 102.7 \\
with the frame gradient & 95.5 & 100.0 & 93.3 & 98.4 & 80.6 & 87.6 & 91.0 & 98.2 & 97.0 & 1.3 & 71.3 & 102.0 \\
Mamba-2 backbone & 95.7 & 97.6 & 81.4 & 95.6 & 74.1 & 55.0 & 54.9 & 97.5 & 91.9 & 2.9 & 37.8 & 107.2 \\
\bottomrule
\end{tabular}
\end{table*}

\begin{figure*}[tp]
\centering
\includegraphics[width=\textwidth]{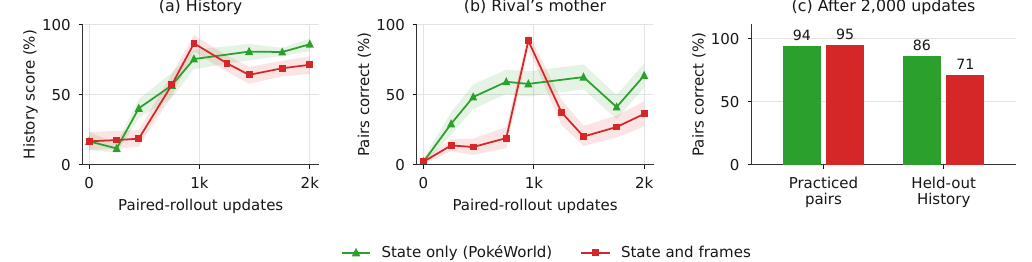}
\caption{\textbf{Effect of gradients through generated frames.}
We compare \ours, whose gradients reach earlier ticks only through the recurrent state, with the variant whose gradients also pass through generated frames.
(a) History and (b) pairs for the rival's mother over paired-rollout updates, with 95\% intervals.
(c) After 2{,}000 updates: practiced pairs (scenes weighted equally) and held-out History (\cref{tab:main}).
With frame gradients, History improves later and fluctuates more, and ends lower despite similar accuracy on practiced pairs.}
\label{fig:an_stopgrad}
\end{figure*}

\paragraph{(a) Stateful training.}
\emph{No carried memory} starts every window with empty memory: the state is reset between play windows, hidden-answer windows begin 48 ticks before the fact appears instead of after a 1{,}536-tick replay, and a field enters the readout loss only after its value has appeared in the current window.
\emph{Readout on the state} replaces the registers with a readout applied directly to the recurrent state (\cref{sec:registers}).
\emph{No hidden answers} sets $\lambda = 1$, removes the noise floor and drops the added hidden-answer windows (\cref{sec:exams}).
\emph{No registers, no readout} removes both the registers and the readout.
\emph{Mamba-2 backbone} applies the stage to the pretrained Mamba-2 model.

\paragraph{(b) Paired rollout training.}
\emph{No history pairs} draws all practice windows from the other classes.
\emph{Recorded context} trains on the same windows, but conditions every prediction on recorded frames instead of generated ones.
\emph{With the frame gradient} lets gradients pass through the generated frames (\cref{fig:gradient}b).
\emph{Mamba-2 backbone} applies the stage to the Mamba-2 model from (a).

\paragraph{The gradient through the frames (\cref{sec:stopgrad}).}
With frame gradients, History improves later: 19\% after 500 updates, compared with 40\% for \ours (\cref{fig:an_stopgrad}a).
Both variants reach similar accuracy on the practiced pairs (95\% and 94\%), but the frame-gradient variant scores lower on held-out History (71\% versus 86\%; \cref{fig:an_stopgrad}c).
Most of its additional errors come from the scene shown in \cref{fig:an_stopgrad}b: the rival's mother repeats her finished greeting in 169 of the 234 rollouts that revisit her house, compared with 95 for \ours.
The story head still separates the two histories just as well (.94).
Allowing frame gradients makes each history-pair window's gradient 1.5--2 times larger.

\begin{table*}[tp]
\centering
\caption{\textbf{Complete main results} (\% passed).
Every column is defined in \cref{app:benchmark}.}
\label{tab:main_all}
\footnotesize
\setlength{\tabcolsep}{2.4pt}
\begin{tabular}{@{}lrrrrrrrrrrrr@{}}
\toprule
 & \multicolumn{5}{c}{Control} & \multicolumn{3}{c}{Persistence} & \multicolumn{3}{c}{Events} & \\
\cmidrule(lr){2-6} \cmidrule(lr){7-9} \cmidrule(lr){10-12}
Model & Effective & Ignored & Branch & Door & Map & Place & Partner & No replay & On time & False$\downarrow$ & History & FVD$\downarrow$ \\
\midrule
Real recording & 100.0 & 100.0 & 100.0 & 100.0 & 100.0 & 100.0 & 100.0 & 100.0 & 100.0 & 0.0 & 100.0 & -- \\
\midrule
Attention, pretrained & 29.4 & 96.9 & 76.9 & 61.4 & 48.1 & 4.5 & 29.0 & 99.9 & 4.8 & 0.0 & 0.1 & 192.6 \\
Mamba-2, pretrained & 38.0 & 92.1 & 66.3 & 87.8 & 71.3 & 5.6 & 32.4 & 98.5 & 9.1 & 0.0 & 0.0 & 133.5 \\
GDN-2, pretrained & 37.2 & 92.3 & 79.2 & 82.9 & 63.0 & 18.4 & 30.9 & 99.1 & 10.9 & 0.3 & 0.0 & 123.2 \\
\midrule
Standard training (GDN-2) & 96.7 & 100.0 & 91.2 & 99.7 & 89.8 & 50.8 & 30.8 & 99.3 & 71.2 & 0.3 & 0.9 & 106.1 \\
\ours (Mamba-2) & 95.7 & 97.6 & 81.4 & 95.6 & 74.1 & 55.0 & 54.9 & 97.5 & 91.9 & 2.9 & 37.8 & 107.2 \\
\ours (GDN-2) & 95.2 & 100.0 & 93.0 & 98.1 & 84.3 & 92.1 & 91.3 & 97.4 & 96.0 & 0.7 & 85.9 & 100.8 \\
\bottomrule
\end{tabular}
\end{table*}

\section{Detailed benchmark results}
\label{app:results}
The main results establish the gains in recall and history-dependent decisions.
Here we report the remaining columns, split the results by context and playthrough, and separate two effects: how scores change as the game progresses, and how recall changes with the time a fact has been off screen.
Ablation results are grouped with their training conditions in \cref{app:training}.

\subsection{Complete benchmark results}
\Cref{tab:main_all} adds the diagnostics Door and Map to \cref{tab:main}.
FVD by screen context is in \cref{tab:fvd_context}; these visual-quality scores complement the tests of game behavior.
\begin{figure*}[tp]
\centering
\includegraphics[width=\textwidth]{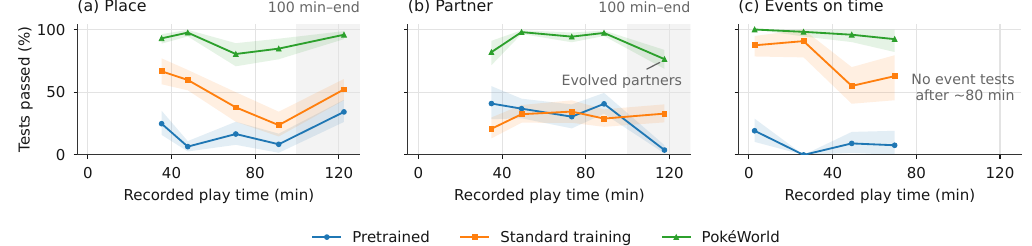}
\caption{\textbf{Performance throughout the game by test type} (breakdown of \cref{fig:gametime}).
Pass rates are plotted at the mean test time in each 20-minute bin; the last bin runs from minute 100 to the end.
We omit bins with fewer than 8 tests (On time tests end near minute 80).
Bands show 95\% intervals.
Compare models within a bin, since maps and scenes change across bins.
Evolved partners account for the Partner dip after minute 100: \ours generates evolved forms correctly in 0--55\% of their tests, compared with 76--100\% for the initial forms.}
\label{fig:gametime_detail}
\end{figure*}

\begin{table}[!tbp]
\centering
\caption{\textbf{FVD by context} (lower is better; 977 / 627 / 769 of 2{,}387 windows; 14 menu windows are too few to score).
Context is determined from the recorded state at the first tick.
Compare models within a column, since smaller sample sizes raise FVD.}
\label{tab:fvd_context}
\footnotesize
\setlength{\tabcolsep}{4pt}
\begin{tabular}{@{}lrrrr@{}}
\toprule
Model & all & battle & overworld & dialogue \\
\midrule
Attention, pretrained & 192.6 & 483.2 & 222.9 & 133.2 \\
Mamba-2, pretrained & 133.5 & 261.8 & 215.7 & 130.4 \\
GDN-2, pretrained & 123.2 & 214.9 & 247.8 & 128.4 \\
\midrule
Standard training (GDN-2) & 106.1 & 202.8 & 150.9 & 108.3 \\
\ours (GDN-2) & 100.8 & 195.7 & 148.2 & 105.3 \\
\bottomrule
\end{tabular}
\end{table}

Most 95\% intervals (\cref{app:scoring}) are within $\pm5$ points; they are widest for Map (36 tests, up to $\pm16$), Door (107 tests, up to $\pm8$) and the baselines' On time (up to $\pm14$ for the standard-training model).

\subsection{Results by context and playthrough}
\Cref{tab:context} splits Place by what hid the map and Branch by input context.
\Cref{tab:partner_runs} splits Partner by held-out playthrough.
The pretrained models pass mostly in the playthroughs with one partner and the standard-training model in those with the other two, as models that favor some species regardless of history would; \ours passes 82--100\% of the tests in every playthrough.
Resampling the nine playthroughs instead of the tests gives a 95\% interval of 88--94\% for \ours.
\begin{table*}[tp]
\centering
\caption{\textbf{Recall by time off screen} (\% passed, three seeds per test).
The first five columns split the benchmark's place tests and battle-start partner tests by how long the answer was hidden; the last two are battle starts whose partner was last shown 2--6\,min earlier (\cref{app:longgap}; not part of \cref{tab:main}).
Chance for the partner is about 33\%.
The pretrained models' rise at 30--48\,s comes from long trainer battles in one small interior.}
\label{tab:span}
\footnotesize
\setlength{\tabcolsep}{4pt}
\begin{tabular}{@{}lrrrrrrr@{}}
\toprule
 & \multicolumn{3}{c}{Place after a battle, menu or fade} & \multicolumn{4}{c}{Partner at a battle start} \\
\cmidrule(lr){2-4} \cmidrule(lr){5-8}
Off screen for & 2--8\,s & 8--30\,s & 30--48\,s & 8--30\,s & 30--90\,s & 2--3\,min & 3--6\,min \\
Tests & 42 & 274 & 97 & 406 & 33 & 31 & 14 \\
\midrule
Attention, pretrained & 15 & 2 & 8 & 29 & 44 & 41 & 19 \\
Mamba-2, pretrained & 2 & 4 & 13 & 32 & 42 & 44 & 14 \\
GDN-2, pretrained & 55 & 8 & 33 & 30 & 44 & 30 & 14 \\
\midrule
Standard training (GDN-2) & 91 & 41 & 60 & 32 & 30 & 30 & 40 \\
\ours (GDN-2) & 94 & 91 & 93 & 92 & 96 & 92 & 79 \\
\bottomrule
\end{tabular}
\end{table*}

\begin{table}[!tbp]
\centering
\caption{\textbf{Results by context} (\% passed).
Place is split by what hid the map (350 battles, 44 screen fades), and Branch by input context (640 / 98 / 136 tests).}
\label{tab:context}
\footnotesize
\setlength{\tabcolsep}{3.5pt}
\begin{tabular}{@{}lrrrrr@{}}
\toprule
 & \multicolumn{2}{c}{Place, after a} & \multicolumn{3}{c}{Branch, in the} \\
\cmidrule(lr){2-3} \cmidrule(lr){4-6}
Model & battle & fade & overworld & dialogue & battle \\
\midrule
Attention, pretrained & 2.4 & 23.5 & 78.8 & 69.0 & 82.8 \\
Mamba-2, pretrained & 3.9 & 21.2 & 88.4 & 51.4 & 59.3 \\
GDN-2, pretrained & 9.6 & 89.4 & 93.3 & 50.3 & 94.1 \\
\midrule
Standard training (GDN-2) & 43.0 & 95.5 & 90.8 & 84.7 & 98.0 \\
\ours (GDN-2) & 91.3 & 97.7 & 96.4 & 83.0 & 99.8 \\
\bottomrule
\end{tabular}
\end{table}

\begin{table}[!tbp]
\centering
\caption{\textbf{Partner by held-out playthrough} (\% passed, three seeds per test).
Playthroughs are numbered and grouped by partner as in \cref{tab:counts}.}
\label{tab:partner_runs}
\footnotesize
\setlength{\tabcolsep}{2.4pt}
\begin{tabular}{@{}lrrrrrrrrrr@{}}
\toprule
 & \multicolumn{3}{c}{Torchic} & \multicolumn{3}{c}{Mudkip} & \multicolumn{3}{c}{Treecko} & \\
\cmidrule(lr){2-4} \cmidrule(lr){5-7} \cmidrule(lr){8-10}
Playthrough & 1 & 4 & 5 & 2 & 6 & 7 & 3 & 8 & 9 & all \\
Tests & 77 & 93 & 42 & 48 & 35 & 57 & 25 & 42 & 32 & 451 \\
\midrule
Attention, pretrained & 6 & 5 & 13 & 86 & 84 & 74 & 3 & 6 & 1 & 29.0 \\
Mamba-2, pretrained & 6 & 8 & 17 & 88 & 89 & 79 & 7 & 11 & 6 & 32.4 \\
GDN-2, pretrained & 2 & 5 & 13 & 88 & 89 & 83 & 4 & 9 & 6 & 30.9 \\
\midrule
Standard training (GDN-2) & 52 & 44 & 43 & 1 & 2 & 1 & 32 & 44 & 34 & 30.8 \\
\ours (GDN-2) & 92 & 90 & 86 & 100 & 100 & 89 & 87 & 94 & 82 & 91.3 \\
\bottomrule
\end{tabular}
\end{table}

\subsection{Play time and time off screen}
Scores can change over a playthrough for two different reasons: later parts of the game have different maps and scenes, and answers can stay hidden for longer.
We look at each separately.

\paragraph{By play time.}
\Cref{fig:gametime_detail} splits the curves of \cref{fig:gametime} by test type.
Because maps and scenes change from bin to bin, models should be compared within a bin rather than one bin with another.

\paragraph{By time off screen.}
\label{app:longgap}
\Cref{tab:span} groups the Place and Partner tests by how long the answer was hidden before the test.
\ours stays above 90\% in every bin of the benchmark tests.
The standard-training model drops from 91\% to 41--60\% once the place has been hidden for more than 8\,s, and stays near chance (33\%) for the partner.
The battle-start Partner tests of \cref{tab:main} cover gaps of up to 46\,s (median 16\,s).
The last two columns add battle starts where the partner was last on screen 2--6\,min earlier, the team is unchanged and the recording passes the grader.
At gaps of 2--3\,min, correct partner generation is 30\% for pretrained GDN-2, 30\% for the standard-training model and 92\% for \ours; at 3--6\,min, it is 14\%, 40\% and 79\%.

\paragraph{An hour-scale decision.}
The stranger's scene in \cref{fig:teaser} depends on a meeting 93\,min earlier.
The story head carries this fact: erasing the head breaks the decision on all 12 analyzed pairs for this scene.
Yet its slowest channel alone would keep only $e^{-9.5}$ of its content over 93\,min (an effective half-life of 6.8\,min).
The fact survives because later observations of story progress refresh the head during the intervening play.

\section{Recurrent-state analysis}
\label{app:analysis}
\setcounter{dbltopnumber}{3}\renewcommand{\dbltopfraction}{0.95}\renewcommand{\dblfloatpagefraction}{0.9}\renewcommand{\bottomfraction}{0.6}\renewcommand{\textfraction}{0.07}
The analyses follow the questions in \cref{sec:analysis}: which facts depend on recurrent state, how the model retains those facts, and how training makes them affect generation.
Unless stated otherwise, they use \ours and the nine held-out playthroughs.
Interventions are graded on closed-loop rollouts with the benchmark protocol.

\begin{table*}[tp]
\centering
\caption{\textbf{State intervention results} (fraction of rollouts, three seeds, one for Story; \cref{sec:analysis}).
Story requires both members of a pair to follow their own histories; for partial transplants (24 pairs), it is the fraction of members that follow the donor's history.
Place scores the correct tile after battle, except in erasure and transplant tests, which score the correct map.
Partner scores the correct Pokémon; Door, Effective and Map are the benchmark columns.}
\label{tab:an_numbers}
\footnotesize
\setlength{\tabcolsep}{4pt}
\begin{tabular}{@{}llrrr@{}}
\toprule
Experiment & Condition & Story & Place & Partner \\
\midrule
Memory window & whole history & .87 & .91 & .91 \\
 & from 2\,s before the last showing & -- & .91 & .89 \\
 & from just after it & -- & .07 & .39 \\
Three fact heads & last seconds + the three fact heads & -- & .63 & .92 \\
 & last seconds + three other heads & -- & .07 & .39 \\
Erasure & none / story / place / partner / control head & .87 / .17 / .91 / .87 / .87 & .93 / .95 / .37 / .94 / .93
 & .97 / .97 / .96 / .35 / .97 \\
Partial transplant & donor share $0 / .25 / .5 / .75 / 1$ & .10 / .10 / .33 / .77 / .85
 & 0 / 0 / .04 / .92 / .93 & .03 / .14 / .49 / .87 / .96 \\
\midrule
 & & \multicolumn{3}{c}{layer 1 / 3 / 5 \quad(generated correctly)} \\
\cmidrule(lr){3-5}
Partner probe & \ours & \multicolumn{3}{c}{.89 / .89 / .88 \quad(.91)} \\
 & stateful training without hidden answers & \multicolumn{3}{c}{.72 / .83 / .62 \quad(.36)} \\
 & pretrained & \multicolumn{3}{c}{.20 / .20 / .26 \quad(.31)} \\
 & standard-training model & \multicolumn{3}{c}{.22 / .16 / .22 \quad(.31)} \\
 & screen latent (control); chance & \multicolumn{3}{c}{.28; .33} \\
\midrule
 & & Door & Effective & Map \\
\cmidrule(lr){3-5}
Rules, 2-s memory & \ours: whole history / 2\,s & .98 / .98 & .95 / .95 & .84 / .85 \\
 & pretrained: whole history / 2\,s & .83 / .83 & .37 / .37 & .63 / .63 \\
First visits & 52 first visits: map / tile, whole history; 2\,s & \multicolumn{3}{c}{1.00 / 1.00; 1.00 / .98} \\
\bottomrule
\end{tabular}
\end{table*}

\subsection{Facts in the weights and in recurrent state}
\begin{figure*}[tp]
\centering
\includegraphics[width=\textwidth]{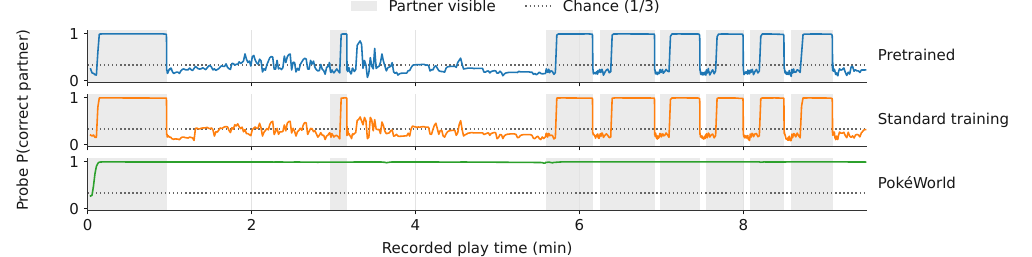}
\caption{\textbf{Partner information over ten minutes of play.}
A probe reads the probability of the true partner from the slowest-channel row in layer 5, head 7, along one held-out playthrough.
Gray regions mark battles, when the partner is visible; the dotted line marks chance.
The pretrained and standard-training models retain partner information only while it is visible; \ours retains it throughout.
Mean probabilities over overworld ticks of all nine held-out playthroughs are .31, .31 and .91, respectively.}
\label{fig:an_latch}
\end{figure*}

\paragraph{Rules in the weights (\cref{sec:weights}).}
Giving \ours only the last two seconds of history leaves Door and Effective unchanged at 98\% and 95\%.
The model also generates the correct map on all 52 first visits, before the map has appeared in the playthrough.
For place and partner, we test short memory starting 16 ticks after the last appearance of the answer (\cref{tab:an_numbers}).

\paragraph{Transplants and erasures (\cref{sec:stored}).}
The identified GDN-2 heads are head 14 of layer 1 for story progress, head 1 of layer 3 for place and head 7 of layer 5 for partner.

We process two playthroughs that differ in one fact up to the point where it is needed: battle starts for partner (48 battles from six recipient-donor pairs), battles on different maps for place (34) and history pairs for story (47).
We replace a layer, head or register bank in the recipient state with the donor's, then grade which fact appears in the rollout; the sweeps over single heads use 24 partner and 11 place battles.
Erasure instead sets a head's state to zero.
Partial transplants interpolate one head toward the donor state.
In the three-head memory test, we add the three fact heads from full-history memory to the short memory described above (\cref{tab:an_numbers}).
With the three fact heads, the player returns to the correct map in 92\% of these rollouts, compared with 99\% from the whole history and 28\% from the short memory alone or with three other heads; the exact tile, which Place scores in this test, is correct in 63\%.
Transplant and erasure tests score the map because their donor and recipient battles take place on different maps.

The same protocol localizes the partner in Mamba-2 after stateful training.
Transplanting head 17 of layer 5 produces the donor's partner in 63\% of rollouts, compared with 15--16\% for other heads.
Erasing that head reduces correct partner generation from 68\% to chance (34\%).

\begin{figure}[!tbp]
\centering
\includegraphics[width=\columnwidth]{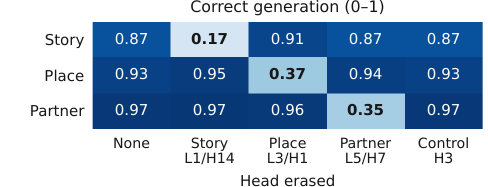}
\caption{\textbf{Selective effects of head erasure.}
Fraction of correct closed-loop rollouts after zeroing one head when a fact is needed.
Story requires both members of a pair to be correct; place requires the correct map after a battle; partner requires the correct Pokémon.
Controls erase head 3 in layers 1, 3 and 5.}
\label{fig:ko}
\end{figure}

\subsection{Retention mechanisms}
\begin{figure*}[tp]
\centering
\includegraphics[width=\textwidth]{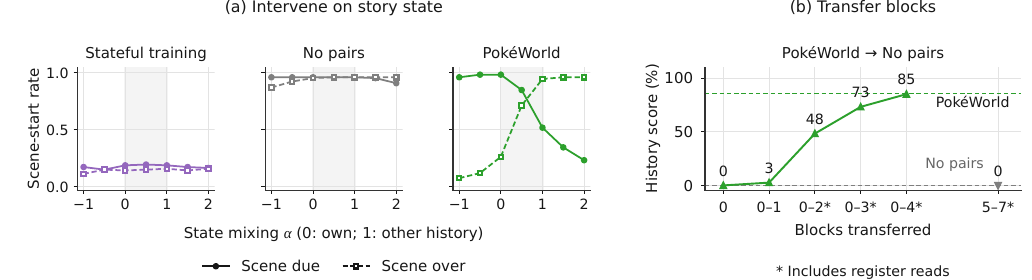}
\caption{\textbf{Intervening on story state and its use.}
(a) Scene-start rates in histories where the scene is due (solid) or over (dashed), as the story head is interpolated by $\alpha$ toward the other history's state (133 pairs).
(b) History score after transplanting \ours's blocks into the model practiced without pairs (* includes register reads; \cref{tab:an_hybrids}).
Block labels are indices: 0 denotes block 0.}
\label{fig:reader}
\end{figure*}

\paragraph{Probes and half-lives (\cref{sec:keep}).}
We fit logistic probes to layer outputs averaged over each tick's tokens, using overworld ticks after the partner has been chosen and leaving one playthrough out.
A probe on the screen latent provides the control.
A channel's half-life is $\ln 2$ divided by its per-tick decay rate, defined as the negative sum of log retention factors over the tick's tokens.
We report the median over overworld or battle ticks of three held-out playthroughs (\cref{tab:halflife}).
All 613 held-out battles show the partner, and 97\% begin within six minutes of the previous battle.
The half-lives in \cref{tab:keepuse} (partner head on the overworld / place head in battles) are 1.1\,s / 33\,s pretrained, 0.8\,s / 35\,s standard training, 1.2\,s / 1.2\,h without registers or readout, 1.1\,s / 3.7\,h with a readout on the state, 14\,min / 2.8\,h without hidden answers, 13\,min / 16\,h for full stateful training and 11\,min / 9.7\,h for \ours.

Head 7 of layer 5 already represents the partner during pretraining: in every model, it gives the best probe accuracy while the partner is on screen.
In the pretrained and standard-training models, that information disappears a quarter of a second after battle.
After stateful training, the same head supports .90--.94 decoding accuracy two minutes later, while a screen-only probe stays near chance (\cref{fig:an_latch}).
Retention increases within 2{,}000--4{,}000 stateful-training updates, ahead of accurate generation (42\% after 4{,}000 updates and 83\% after 8{,}000).
Without hidden answers, the partner head reaches a similar half-life (14\,min), but generation remains at chance.

\begin{table}[!htbp]
\centering
\caption{\textbf{Retention half-lives in fact heads.}
Values are for the slowest channel of each head on overworld and battle ticks; Mamba-2 has one retention per head.
L1 h14 means layer 1, head 14.
Bold marks the context where the fact is off screen.
\emph{Next head} is the longest half-life among the layer's heads other than its fact heads, measured on overworld ticks for \ours with the same backbone.}
\label{tab:halflife}
\small
\setlength{\tabcolsep}{3.5pt}
\begin{tabular}{@{}lrrrrr@{}}
\toprule
 & \multicolumn{2}{c}{Pretrained} & \multicolumn{2}{c}{\ours} & Next \\
\cmidrule(lr){2-3} \cmidrule(lr){4-5}
Fact head & overw. & battle & overw. & battle & head \\
\midrule
\multicolumn{6}{@{}l}{\emph{GDN-2}} \\
Story (L1 h14)   & 3\,s & 0.3\,s & 11\,min & 7\,min & 3\,min \\
Place (L3 h1)    & 2\,s & 33\,s  & 7\,min  & \textbf{9.7\,h} & 3\,min \\
Partner (L5 h7)  & 1\,s & 2\,s   & \textbf{11\,min} & 2\,min & 51\,s \\
\multicolumn{6}{@{}l}{\emph{Mamba-2}} \\
Place (L5 h16)   & 0.8\,s & 1.3\,s & 36\,s & \textbf{2\,min} & 0.7\,s \\
Partner (L5 h17) & 1.6\,s & 1.5\,s & \textbf{5\,min} & 10\,s & 0.7\,s \\
\bottomrule
\end{tabular}
\end{table}

\begin{table}[!tbp]
\centering
\caption{\textbf{Retention and generated recall.}
\emph{Kept for} gives the fact head's half-life while its fact is off screen, by order of magnitude; exact values are in the text.
\emph{Right} is the percentage of tests with the correct partner or tile after battle.
Place includes only battle returns here, unlike \cref{tab:main}.}
\label{tab:keepuse}
\small
\setlength{\tabcolsep}{4pt}
\begin{tabular}{@{}lrrrr@{}}
\toprule
 & \multicolumn{2}{c}{Partner} & \multicolumn{2}{c}{Place} \\
\cmidrule(lr){2-3} \cmidrule(lr){4-5}
Model & kept for & right & kept for & right \\
\midrule
Pretrained & seconds & 31 & seconds & 10 \\
Standard training & seconds & 31 & seconds & 43 \\
\midrule
\multicolumn{5}{@{}l}{\emph{Stateful training}} \\
\quad no registers, no readout & seconds & 41 & hours & 82 \\
\quad readout on the state & seconds & 52 & hours & 88 \\
\quad no hidden answers & minutes & 36 & hours & 54 \\
\quad full & minutes & 90 & hours & 88 \\
\midrule
\ours & minutes & 91 & hours & 91 \\
\bottomrule
\end{tabular}
\end{table}

\paragraph{Retention edits and update rules (\cref{sec:keep}).}
\label{app:updaterule}
We replay recorded frames in the stateful-training model while changing one term in a fact head for the interval when its fact is off screen.
Retention edits either replace all channel factors with their mean, replace them with the slowest channel's factor, or permute the factors across channels.
A separate edit sets the erase term to zero.
Place edits span 108 battles; partner edits span 10--60\,s off screen over 180 battles, with three seeds (\cref{fig:an_edits}).
Applying the same edits to another head in the layer leaves performance unchanged (84--91\%).

Mamba-2 updates each head by $h_i = e^{\Delta_i a}\,h_{i-1} + \Delta_i\, x_i B_i^\top$, where $a<0$ is the head's learned decay, and $x_i$ and $B_i$ are projections of the current token.
The step $\Delta_i$ is shared within a head at each token and controls both retention and writing; there is no separate erasure term.
We count a head as retaining information through battle when its battle half-life exceeds 30\,s.
GDN-2 has 7 such heads out of 128 before stateful training and 20 afterward; these heads write at 0.87 of their overworld rate.
Mamba-2 has none out of 352 before training and one afterward, writing at 0.006 of its overworld rate.
No single edit of Mamba-2's fact heads improves Partner by more than 10 points or improves Place at all.

\subsection{Using stored story information}
\paragraph{Story information during paired rollout training (\cref{sec:use}).}
On the 47 analyzed history pairs, correct decisions rise from 47\% after 500 paired-rollout updates to 87\% after 2{,}000.
A linear probe of the story head already separates the histories in 91\% of pairs after stateful training and stays at 94--96\% throughout paired rollout training.
Practice without pairs also retains a 94\% probe score.
Before stateful training, this head is not the best story representation: it separates 70\% of pairs in the pretrained model, ranking second in its layer.

\paragraph{Parameters that use story state (\cref{sec:use}).}
After building each test's memory, we interpolate its story head by a fraction $\alpha$ toward the other history's state (133 pairs, one seed; \cref{fig:reader}a).
We also form hybrid models by transplanting parameter groups between \ours and the model practiced without pairs.
Both started from the same stateful-training weights (133 pairs, three seeds; \cref{tab:an_hybrids}).
Transplanting blocks 0--4 transfers the ability to use story history; no smaller parameter group we tested recovers the same score.
In the model practiced without pairs, this transplant brings the state-intervention curves to within three points of \ours's.
{\widowpenalty=10000\par} %

\begin{table}[!htbp]
\centering
\caption{\textbf{Parameter transplants between paired-rollout models.}
History scores (\%, 133 pairs, three seeds) after moving part of \ours into the model practiced without pairs, or vice versa.
Their original scores are 85.9\% and 0.2\%, respectively.
Reads are the register reads in blocks 1, 3, 5 and 7.
Transplanting all reads into the stateful-training model raises its score from 16.8\% to 46.9\%.}
\label{tab:an_hybrids}
\footnotesize
\setlength{\tabcolsep}{2.5pt}
\begin{tabular}{@{}lrr@{}}
\toprule
Part moved & into no pairs & into \ours \\
\midrule
blocks 0--4, reads 1, 3 & \textbf{85.1} & 0.5 \\
blocks 0--3, reads 1, 3 & 73.3 & \\
blocks 2--4, reads 1, 3 & 60.1 & \\
blocks 0--2, reads 1, 3 & 48.5 & 5.9 \\
blocks 0--2 & 26.1 & \\
blocks 3--4 & 7.6 & \\
blocks 0--1 & 3.0 & \\
block 0 / 1 / 2 & 0.4 / 2.0 / 8.1 & \\
query projection of block 1 & 0.2 & \\
GDN-2 layers, blocks 0--4 / 0--2 & 33.9 / 12.7 & \\
feed-forward layers, blocks 0--4 & 3.1 & \\
all GDN-2 / feed-forward layers & 37.9 / 2.9 & \\
all adaLN layers & 0.7 & \\
all reads & 2.4 & 78.7 \\
blocks 5--7, reads 5, 7 & 0.2 & 86.4 \\
everything but the reads & 78.7 & \\
\bottomrule
\end{tabular}
\end{table}

\begin{figure*}[p]
\centering
\includegraphics{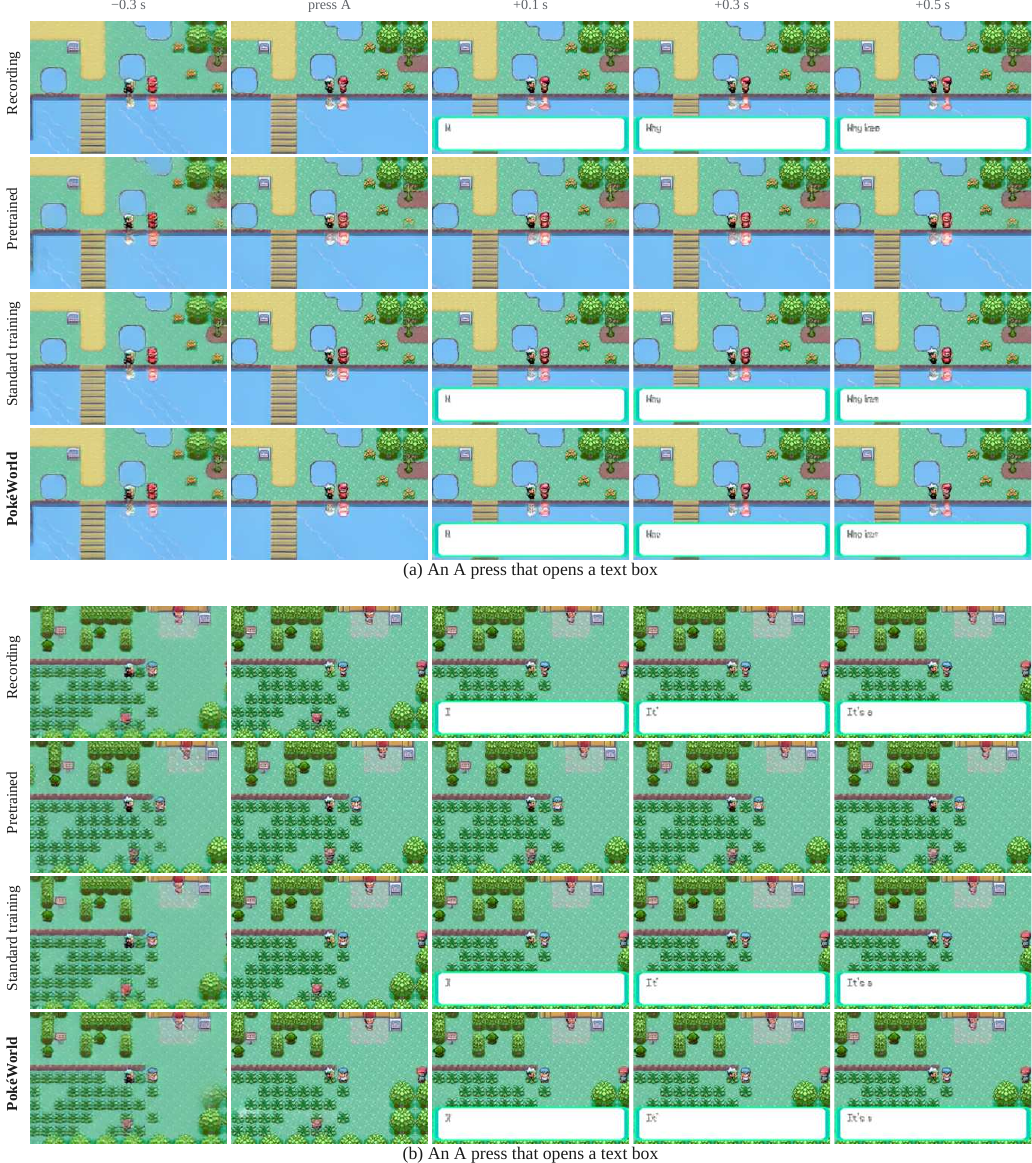}
\caption{\textbf{Effective.}
The pretrained model does not open the text box; the standard-training model and \ours do.}
\label{fig:res_effective}
\end{figure*}

\begin{figure*}[p]
\centering
\includegraphics{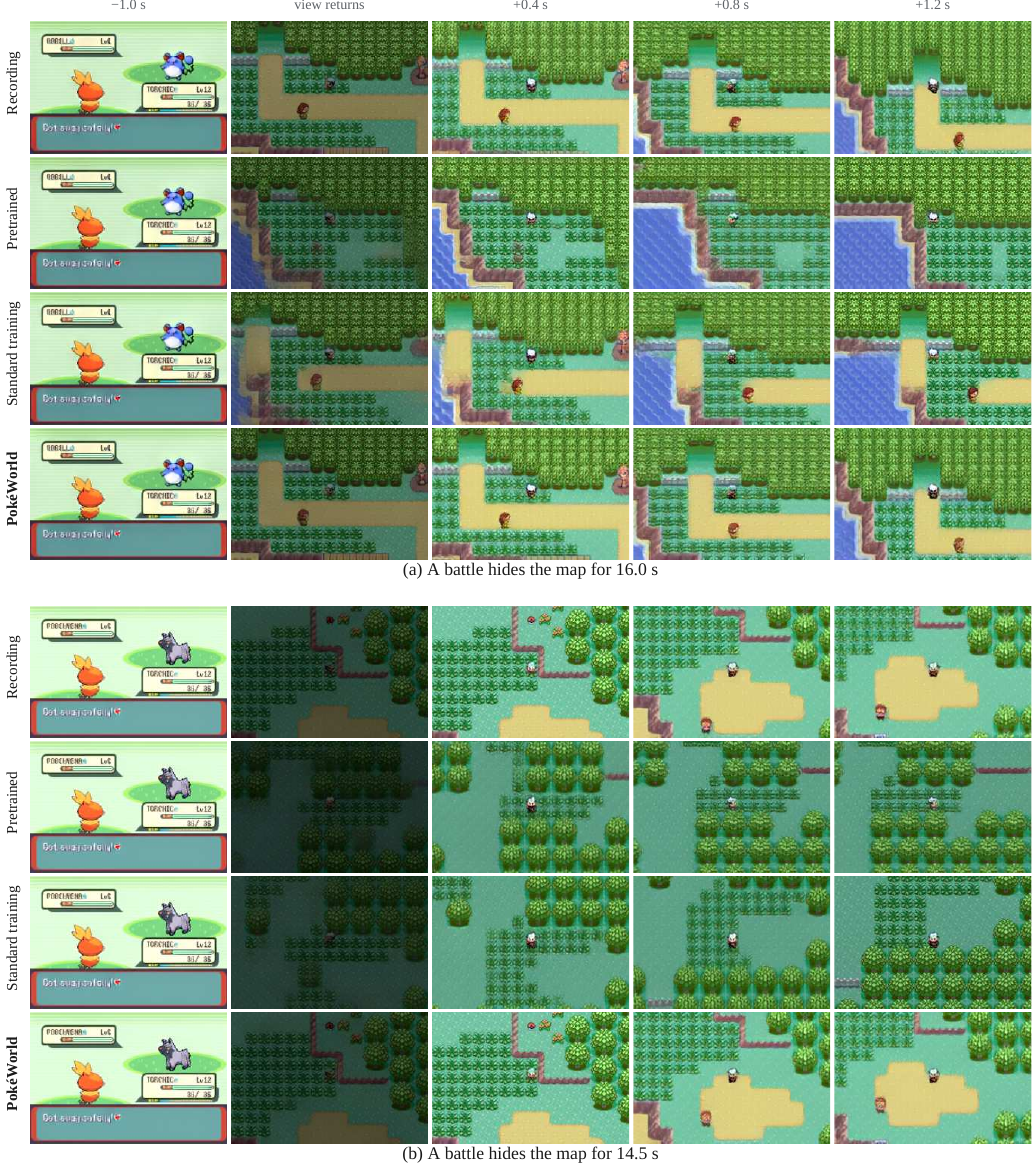}
\caption{\textbf{Place.}
After the battle, the recording and \ours return to the map the player left; the pretrained and standard-training models show a different place.}
\label{fig:res_place}
\end{figure*}

\begin{figure*}[p]
\centering
\includegraphics{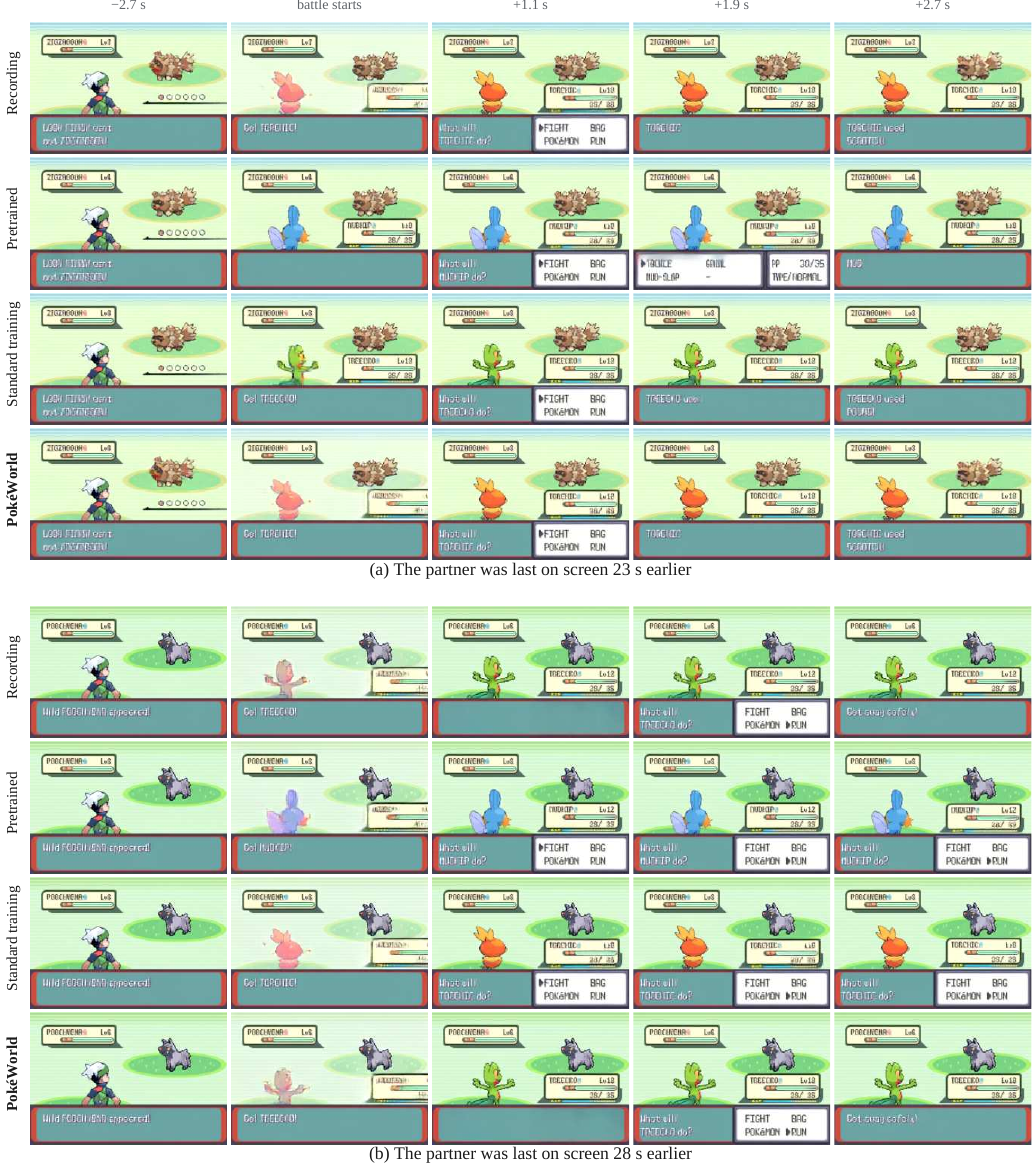}
\caption{\textbf{Partner.}
The partner appears at the lower left.
Only \ours matches the recorded partner, orange in (a) and green in (b).}
\label{fig:res_partner}
\end{figure*}

\begin{figure*}[p]
\centering
\includegraphics{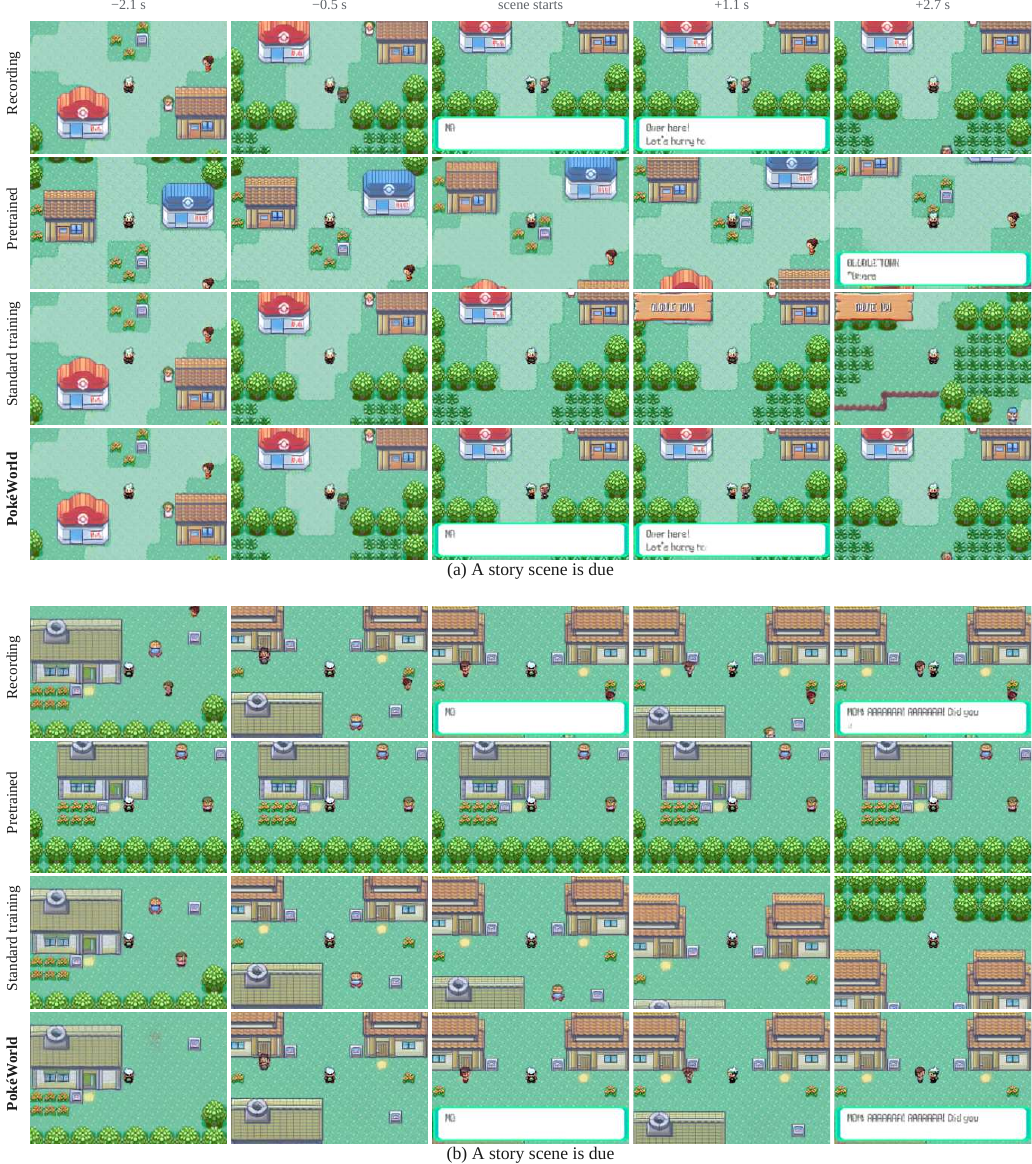}
\caption{\textbf{On time.}
(a) The rival calls the player over; (b) the mother calls after the player.
Only \ours starts both scenes on time.}
\label{fig:res_on_time}
\end{figure*}

\begin{figure*}[p]
\centering
\includegraphics{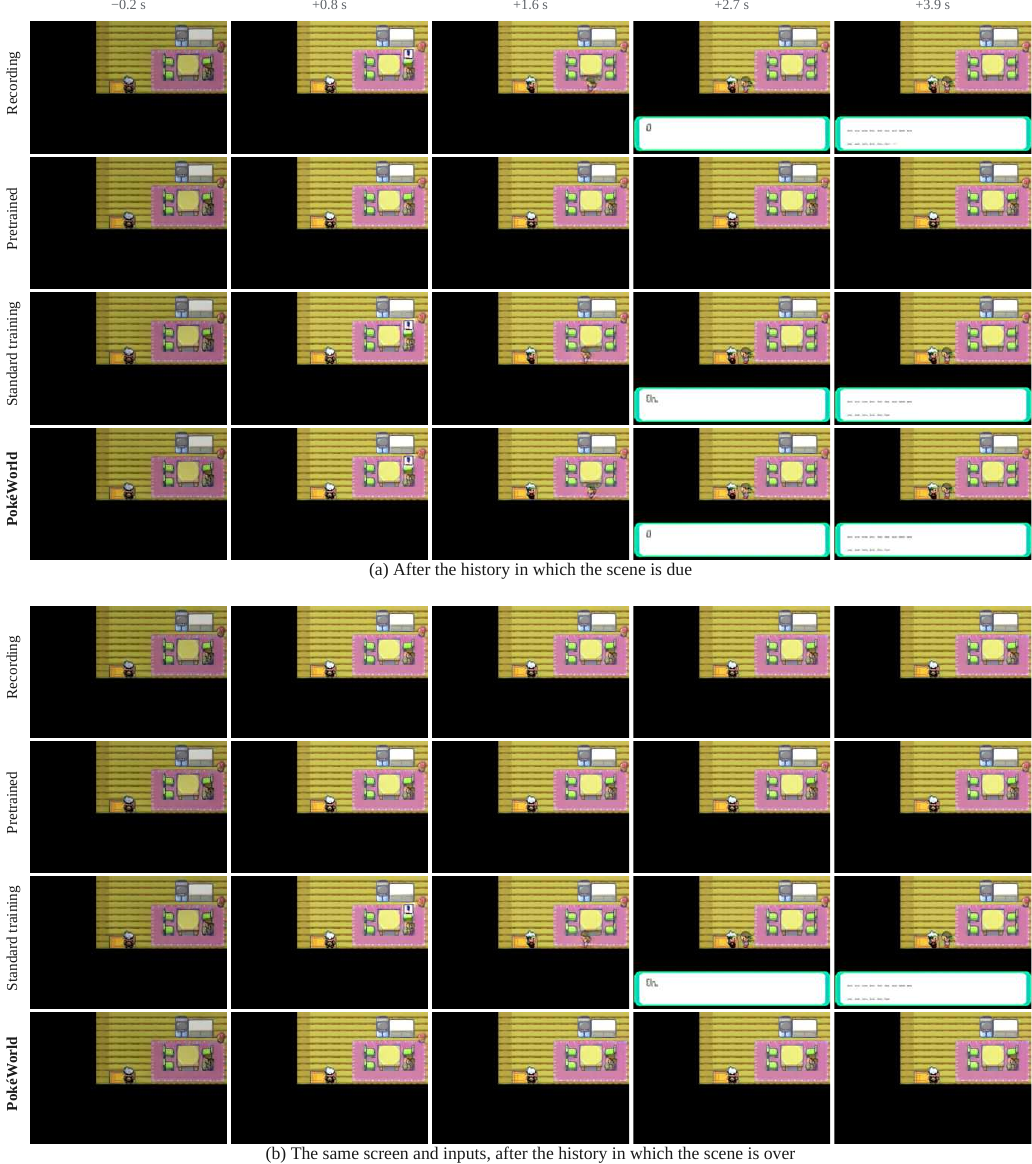}
\caption{\textbf{History.}
The pretrained model never starts the greeting of the rival's mother, the standard-training model starts it after both histories, and \ours starts it only where it is due.}
\label{fig:res_history}
\end{figure*}

\begin{figure*}[p]
\centering
\includegraphics{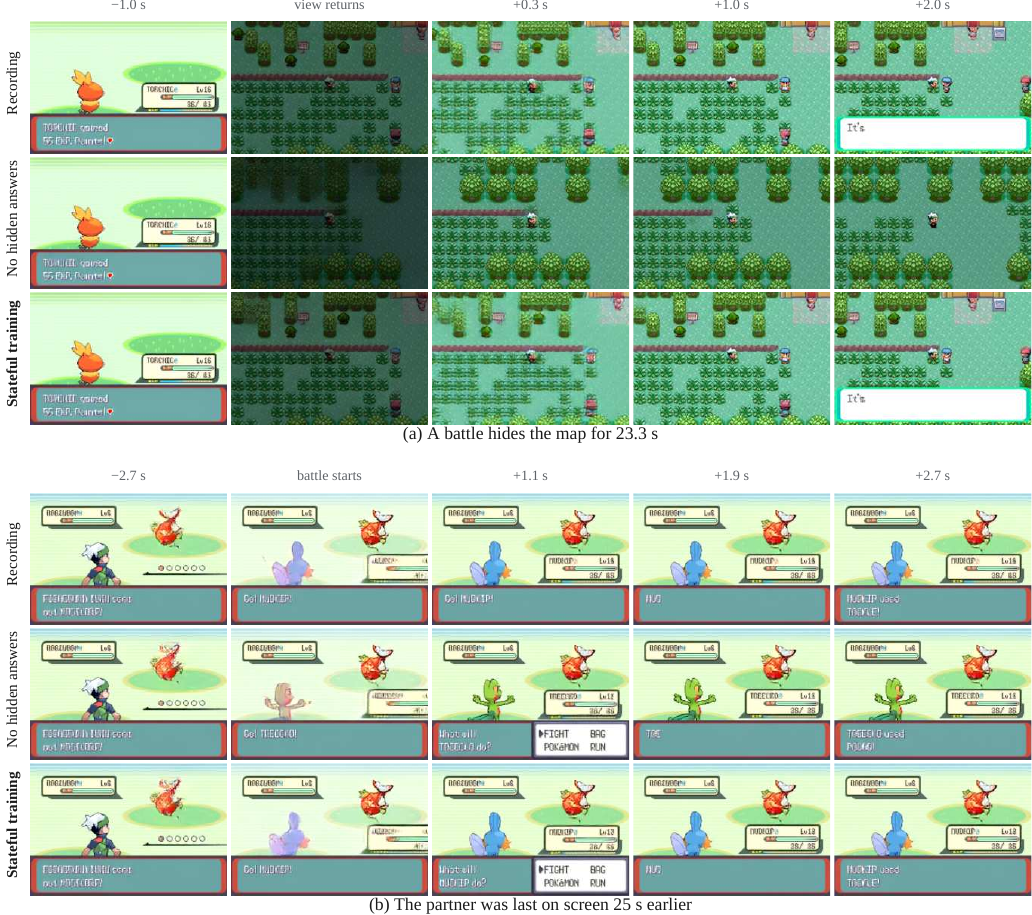}
\caption{\textbf{Place and Partner without hidden answers} (stateful training, 16k updates).
(a) After the battle, the model trained without hidden answers returns to a different place; (b) it sends out a different partner, green instead of blue.
The full model of this stage matches the recording in both.}
\label{fig:res_abl_hidden}
\end{figure*}

\begin{figure*}[p]
\centering
\includegraphics{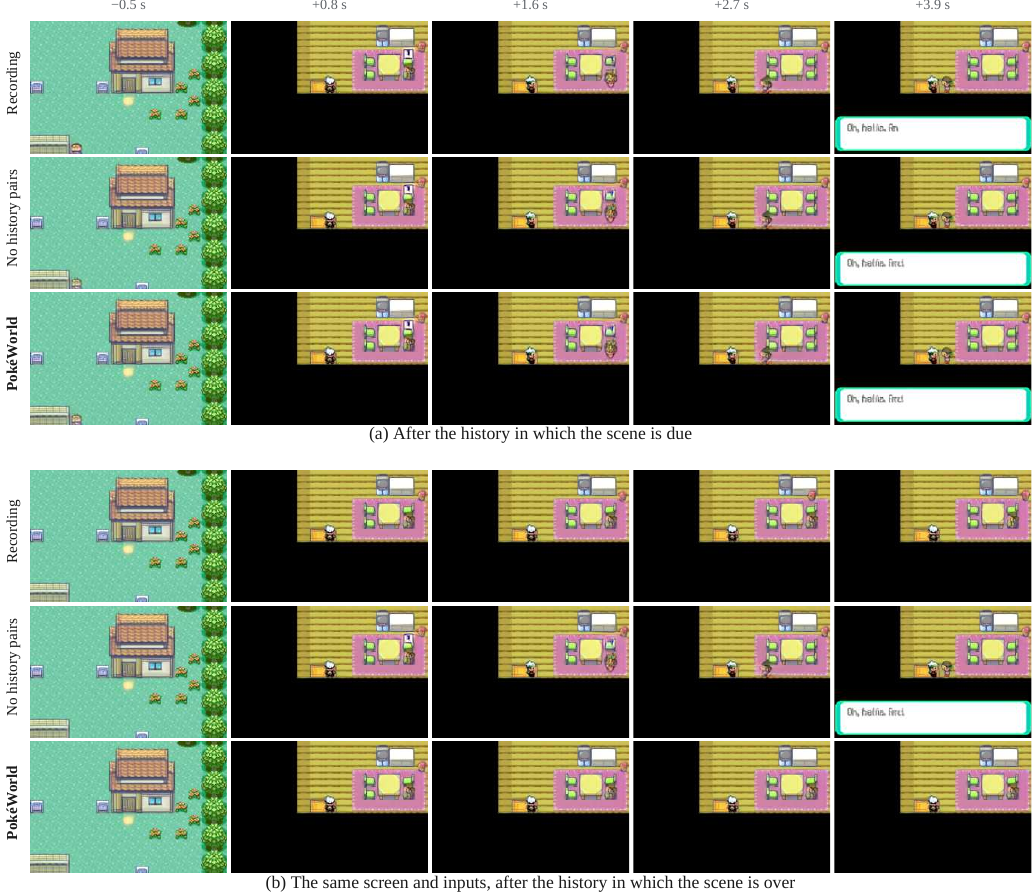}
\caption{\textbf{History without history-pair training.}
The model trained without history pairs produces the greeting of the rival's mother (+3.9\,s) after both histories; \ours produces it only where the scene is due.}
\label{fig:res_ablation}
\end{figure*}

\nolinenumbers
\begin{samepage}
\section{Qualitative examples}
\label{app:gallery}
\renewcommand{\dblfloatpagefraction}{0.5}
All examples use the benchmark decoder.
\Cref{fig:res_effective,fig:res_place,fig:res_partner,fig:res_on_time,fig:res_history} compare closed-loop rollouts of pretrained GDN-2, the standard-training model and \ours in that order, and \cref{fig:res_abl_hidden,fig:res_ablation} two ablations.
Every model receives the same recorded history and inputs; the rollouts shown use seed 0.
\ours, or in an ablation its stage's full model, passes each shown test with all three seeds and another model fails it; among these, we chose examples that read at a glance.
Ignored, No replay and False are not compared, since every model passes most of them (\cref{tab:main}).
\par
\end{samepage}

\clearpage
\begin{strip}
\centering
\includegraphics{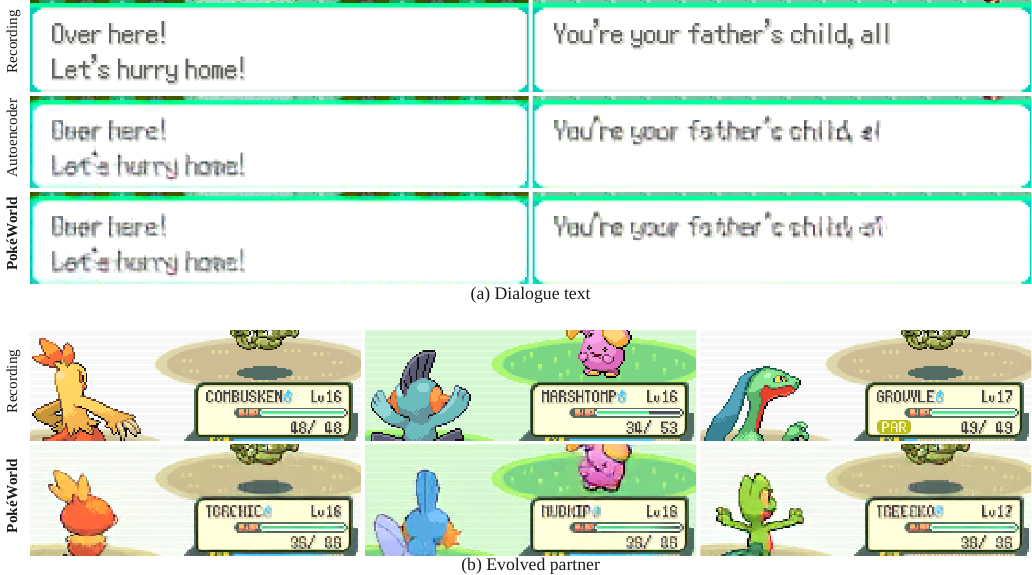}
\captionof{figure}{\textbf{Failure cases.}
(a) Dialogue text in two held-out scenes: the recording, its reconstruction by the frame autoencoder (Wan 2.2 VAE latents decoded with TAEHV), and the rollout of \ours.
(b) One test of each evolved form: the recording shows the evolved partner, and \ours generates its initial form.}
\label{fig:failures}
\end{strip}
\section{Failure cases}
\label{app:failures}
\Cref{fig:failures} shows two limitations that remain.

\paragraph{Text.}
Dialogue appears at the right time and with the right line, but its letters are rendered with low fidelity.
This loss is already present in the frame autoencoder: decoding the recorded latents alone blurs the letters, whose strokes are one pixel wide, and \ours generates text with similar fidelity.
Our graders therefore identify which line of dialogue is shown, not its letters (\cref{app:graders}).

\newpage %
\paragraph{Evolved partners.}
Late in the game the partner evolves into a new form.
\ours generates the evolved form in 36\% of tests with an evolved partner, compared with 95\% for the initial forms, and most often draws the partner's initial form instead.
We attribute this to scarce data: evolved forms account for 8\% of the battle starts in the scripted training playthroughs (69--153 per form, compared with 1{,}141--1{,}256 per initial form), and only the most frequent evolved form is generated correctly (55\%).
The benchmark has 26 such tests, all after minute 100 (\cref{fig:gametime_detail}).

\end{document}